%% file: main.tex
\documentclass[10pt,twocolumn,letterpaper]{article}

\usepackage[pagenumbers]{cvpr}
\usepackage{graphicx}
\usepackage{url}
\usepackage{bbm}
\usepackage[ruled,vlined,linesnumbered]{algorithm2e}
\usepackage{booktabs}
\usepackage{multirow}
\usepackage{array}
\usepackage{tabularx}
\usepackage{makecell}
\usepackage{caption}
\usepackage{adjustbox}
\usepackage{colortbl}
\usepackage{xcolor}
\usepackage{wrapfig}
\usepackage[table]{xcolor}
\usepackage{refcount}
\usepackage{graphicx}
\usepackage{subcaption}
\newcommand{\myeqref}[1]{Eq.~\hyperref[#1]{(\getrefnumber{#1})}}

\definecolor{linecolor1}{RGB}{230, 234, 217}
\definecolor{linecolor2}{RGB}{214, 222, 194}
\definecolor{linecolor3}{RGB}{196, 207, 170}
\definecolor{secondbestcolor}{RGB}{224, 237, 250}
\newcommand{\bestresult}[1]{\cellcolor{linecolor1}\textbf{\boldmath #1}}
\newcommand{\secondbestresult}[1]{\cellcolor{secondbestcolor}#1}

\newcommand{\modelname}{\textbf{DASH}\xspace}
\newcommand{\modelnamenc}{DASH\xspace}

\input{preamble}
\definecolor{cvprblue}{rgb}{0.21,0.49,0.74}
\usepackage[pagebackref,breaklinks,colorlinks,allcolors=cvprblue]{hyperref}

\def\confName{CVPR}
\def\confYear{2027}

\title{Accelerating World Action Models at Test Time via Parallel Sampling}

\author{%
\adjustbox{max width=\textwidth}{%
Yuanzhe Liu\textsuperscript{1}\hspace{0.7em}
Dongxing Mao\textsuperscript{2}\hspace{0.7em}
Weicheng YU\textsuperscript{3}\hspace{0.7em}
Gen Li\textsuperscript{4}\hspace{0.7em}
Jianchong Chen\textsuperscript{1}\hspace{0.7em}
Jingyuan Zhu\textsuperscript{3}}\\
\adjustbox{max width=\textwidth}{%
Tianjiao Yu\textsuperscript{1}\hspace{0.7em}
Yanbang Li\textsuperscript{5}\hspace{0.7em}
Yuejiang Liu\textsuperscript{6,\textdagger}\hspace{0.7em}
Ismini Lourentzou\textsuperscript{1,\textdagger}\hspace{0.7em}
Mengdi Xu\textsuperscript{5,\textdagger}}\\[0.5em]
\textsuperscript{1}University of Illinois Urbana-Champaign\quad
\textsuperscript{2}National University of Singapore\\
\textsuperscript{3}University of Pennsylvania\quad
\textsuperscript{4}Nanyang Technological University\\
\textsuperscript{5}IIIS, Tsinghua University\quad
\textsuperscript{6}Stanford University
}

\begin{document}
\twocolumn[{%
\renewcommand\twocolumn[1][]{#1}%
\maketitle
\begin{center}
    \centering
    \captionsetup{type=figure}
    \includegraphics[width=0.99\textwidth]{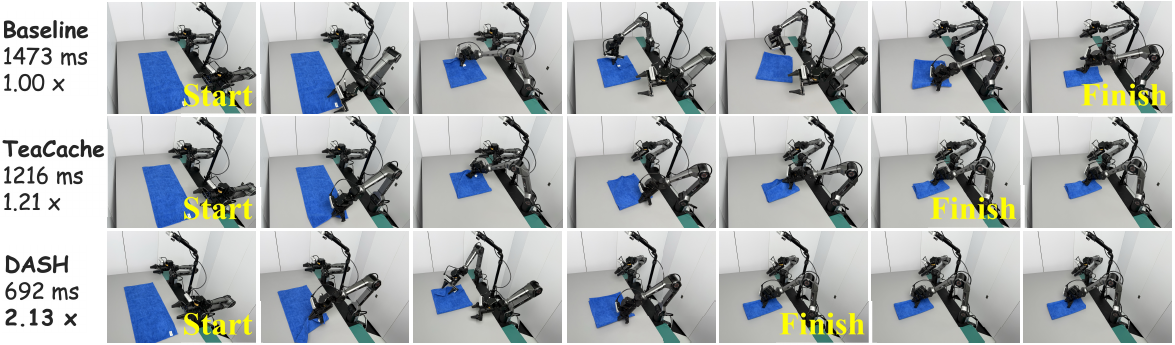}
    \vspace{-0.3cm}
    \caption{
        Sequential sampling (Baseline), TeaCache~\citep{liu2025timestep}, and DASH on the real-world
        ``Fold a Towel'' task with Cosmos Policy~\citep{kim2026cosmos}.
        Each row ends when the robot completes the fold.
        The times and speedups on the left refer to inference per action chunk.
    }
    \label{fig:teaser}
\end{center}%
}]
\begingroup
\renewcommand{\thefootnote}{\fnsymbol{footnote}}
\footnotetext[2]{Corresponding authors.}
\endgroup
\input{sec/0_abstract}    
\input{sec/1_intro}
\input{sec/2_related_work}
\input{sec/3_method}

\input{sec/4_experiment}

\input{sec/6_qualitative}

\input{sec/5_conclusion}

{
    \small
    \bibliographystyle{ieeenat_fullname}
    \bibliography{main}
}

\appendix
\input{sec/X_suppl}

\end{document}

%% file: sec/0_abstract.tex
\begin{abstract}
World Action Models (WAMs) offer a promising approach to robot learning, but iterative sampling incurs substantial inference latency, limiting closed-loop responsiveness. Fast samplers and caching methods reduce the number or cost of model evaluations but typically retain sequential sampling dependencies. We present \modelname{}, a training-free framework that accelerates pretrained WAMs through parallel trajectory refinement with action-aware acceptance. \modelnamenc{} initializes denoising states using joint video--action velocity extrapolation from the last accepted state and refines multiple positions concurrently through Picard iteration, reducing sequential execution depth. Its acceptance criterion uses offline-calibrated sensitivities to estimate how sampling inconsistencies in both modalities contribute to final-action deviation from sequential sampling. It accepts a contiguous prefix whose cumulative estimated contribution satisfies position-dependent budgets, determining how far the sampling window advances. Our approach achieves $1.89$--$2.66\times$ wall-clock speedups on RoboTwin 2.0 and $1.75$--$2.04\times$ on LIBERO-Plus over sequential sampling across multiple WAMs, while maintaining comparable task performance. Evaluation on three real-world manipulation tasks of increasing difficulty demonstrates a favorable performance--latency trade-off.
\end{abstract}

%% file: sec/1_intro.tex
\section{Introduction}
\label{sec:introduction}

Robot learning requires policies that translate observations of the physical environment into effective actions. World Action Models (WAMs)~\citep{intelligence2604pi0,ye2026world,kim2026cosmos,li2026causal,bi2026motus,li2026efficient,ye2026gigaworld,team2026motubrain,chen2026abot,team2026gigaworld,yuan2026fast} connect visual dynamics modeling with action generation, allowing policies to draw on physical priors learned from video. However, WAMs that jointly predict visual futures and actions must process high-dimensional video representations alongside action states during iterative sampling~\citep{bi2026motus,ye2026world}. Generating an action chunk can involve repeated evaluations of an expensive video-generation backbone, with successive sampling updates depending on preceding states. The resulting latency delays action updates based on new observations, potentially slowing the robot's response to environmental changes. Reducing inference latency is important for translating WAM capabilities into responsive closed-loop control.

A range of methods has been developed to accelerate sampling in diffusion- and flow-based models, including those used for robot control. One category uses distillation to reduce sampling steps~\citep{akbari2026flash,lyu2026dido,prasad2024consistency} or lightweight architectures and simplified generation pipelines to reduce computation~\citep{yuan2026fast,li2026light}. These approaches require additional training and model adaptation. Another category accelerates pretrained models at test time: fast numerical solvers reduce model evaluations~\citep{lu2022dpm,lu2025dpm}, while caching reuses features or model outputs across denoising steps~\citep{liu2025timestep,lyu2025fastercache}. However, aggressive step reduction or computational reuse can compromise sampling accuracy. In WAMs, inaccurate visual estimates under few-step sampling can also impair action prediction~\citep{ye2026world}. These approaches primarily reduce the number or cost of model evaluations, while generally retaining sequential dependencies between sampling steps.

As a complementary approach, parallel sampling trades additional computation for lower sequential execution depth in pretrained diffusion models. \citet{shih2023parallel} refine multiple denoising positions concurrently through Picard iteration, \citet{tang2024accelerating} accelerate fixed-point iteration for triangular nonlinear equations, and \citet{lu2025parasolver} develop a hierarchical solver based on banded nonlinear equations. These methods require no retraining and empirically preserve quality comparable to sequential sampling. However, effective parallel refinement in WAMs requires deciding when to accept intermediate estimates without excessive refinement. In joint video--action generation, inconsistencies in either modality can affect the action chunk through subsequent updates. Local state changes or residual magnitudes alone do not directly quantify this downstream influence, motivating acceptance decisions guided by the estimated impact on action output.

To address these challenges, we introduce \modelname{}, a parallel sampling framework that combines joint video--action initialization with action-aware acceptance, without changing pretrained WAM architectures or parameters. A single joint velocity prediction at the last accepted state initializes newly entering video and action states through extrapolation. These estimates are refined concurrently through Picard iteration within a sliding window. To guide window advancement, \modelnamenc{} estimates how local sampling inconsistencies in both modalities propagate through subsequent denoising steps to affect the final action chunk. It uses offline-calibrated velocity sensitivities and the cross-modal propagation weights to convert predecessor-state changes into estimated final-action contributions, requiring no additional model evaluations for scoring. The method accepts a contiguous prefix whose cumulative estimated contribution, including contributions from previously accepted positions, satisfies position-dependent budgets. This guides acceptance by the estimated influence on the action output while retaining unaccepted estimates for refinement.

We evaluate \modelnamenc{} on RoboTwin 2.0~\citep{chen2025robotwin} using four WAMs: Motus~\citep{bi2026motus}, Efficient-WAM~\citep{li2026efficient}, X-WAM~\citep{guo2026unified}, and ImageWAM-4B~\citep{zhang2026imagewam}, comparing against TeaCache~\citep{liu2025timestep}, DPM-Solver++~\citep{lu2025dpm}, and ParaSolver~\citep{lu2025parasolver}. We additionally evaluate on LIBERO-Plus~\citep{fei2025libero} to assess performance under controlled distribution shifts. Beyond simulation, we evaluate Motus~\citep{bi2026motus}, Efficient-WAM~\citep{li2026efficient}, and Cosmos Policy~\citep{kim2026cosmos} on three real-world manipulation tasks of increasing difficulty. Figure~\ref{fig:teaser} illustrates towel folding with Cosmos Policy, achieving a $2.13\times$ inference speedup over sequential sampling. Our key contributions are summarized as follows:
\begin{itemize}
    \item We propose \modelname{}, a parallel sampling framework for pretrained WAMs that reduces sequential depth by refining denoising positions concurrently, without modifying model architectures or parameters.
    \item We introduce joint anchor-velocity initialization and a cumulative acceptance criterion that accounts for the estimated contributions of video and action sampling inconsistencies to final-action deviation.
    \item We evaluate multiple WAMs, obtaining $1.89$--$2.66\times$ wall-clock speedups over sequential sampling on RoboTwin 2.0~\citep{chen2025robotwin}, $1.75$--$2.04\times$ on LIBERO-Plus~\citep{fei2025libero}, and $1.71$--$2.21\times$ based on average inference latency across three real-world tasks, maintaining task performance.
\end{itemize}

%% file: sec/2_related_work.tex
\section{Related Work}
\label{sec:related-work}

\textbf{World Action Models.} Advances in video generation have motivated robot policies that predict future observations to support dynamics modeling and action prediction~\citep{du2023learning,wu2024unleashing,zhou2024robodreamer,bharadhwaj2024gen2act,won2025dual,cheang2024gr,kim2026cosmos,zhou2025act2goal,liu2026palm,yu2026coda,li2026robotic}. World Action Models (WAMs)~\citep{wu2024unleashing,cheang2024gr,cen2025worldvla,guo2024prediction,ye2026world,ye2026gigaworld,sun2026himem,zhao2026frappe,yuan2026adaworldpolicy,deng2026dexworldmodel,team2026motubrain,ma2026dit4dit,cai2026aha,yang2026memorywam,du2023learning,du2024video,hu2024video,guo2026video} integrate visual prediction with action generation. Joint approaches include DreamZero~\citep{ye2026world} and Cosmos Policy~\citep{kim2026cosmos}, which incorporate actions into video generative models~\citep{ye2026world,kim2026cosmos}, and UWM and CoVAR, which couple visual and action generation within diffusion frameworks~\citep{zhu2025unified,yang2025covar}. Other approaches generate future visual trajectories and infer actions through inverse dynamics or causal action prediction~\citep{pai2025mimic,li2026causal,hu2024video,feng2025vidarc}. Iterative denoising can introduce inference cost~\citep{liang2025video,bi2026motus}, while open-loop visual predictions may diverge from execution~\citep{du2023learning,zhou2025act2goal}. We focus on training-free parallel sampling for pretrained WAMs by concurrently refining multiple denoising positions without modifying their architectures or parameters.

\noindent\textbf{Efficient Inference for Generative Policies.} Iterative sampling incurs inference latency through repeated, sequential model evaluations. Fast diffusion and flow solvers reduce the number of evaluations~\citep{song2020denoising,lu2022dpm,lu2025dpm}, while distillation enables few-step generation, including action generation in robot policies~\citep{prasad2024consistency,wang2024one,liu2026efficient,zuo2026mars,zhang2026world,yang2026realtime,niu2026realtime}. Caching and feature prediction reduce evaluation costs by reusing computations~\citep{liu2025timestep,liu2025reusing,lyu2025fastercache}, but retain sequential dependencies between sampling positions. Parallel sampling addresses these dependencies by refining multiple positions concurrently~\citep{shih2023parallel,lu2025parasolver,tang2024accelerating,so2025pcm}. We extend this direction to pretrained diffusion- or flow-based WAMs through trajectory initialization and adaptive window advancement. Our advancement criterion accounts for video--action coupling using estimated contributions of sampling inconsistencies in both modalities to deviations in the action chunk.

%% file: sec/3_method.tex
\section{Method}
\label{sec:method}

\begin{figure*}[t]
    \centering
    \includegraphics[width=\textwidth]{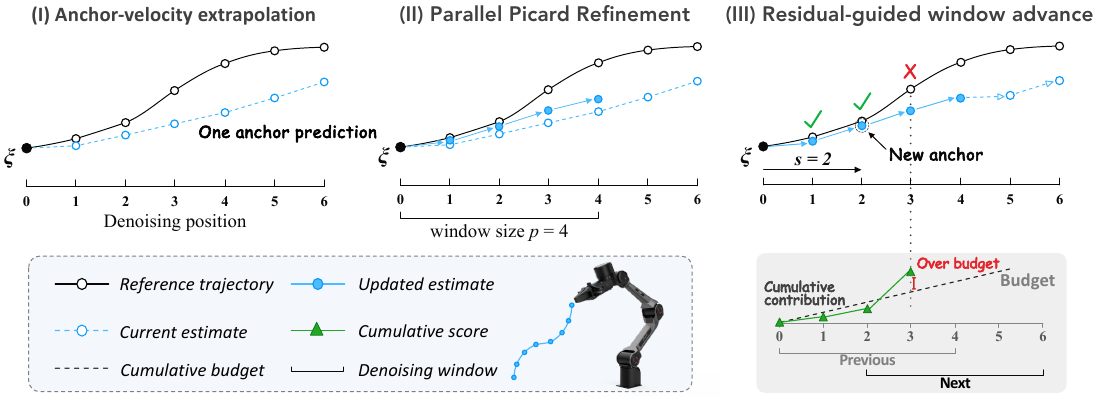}
    \vspace{-0.6cm}
    \caption{
    \textbf{Overview of \modelname{}.}
    Curves illustrate joint video--action denoising states; the black
    curve is the sequential Euler reference from the same initial state.
    (I) Anchor-velocity extrapolation initializes new states using one
    joint velocity prediction at the last accepted state (anchor).
    (II) Parallel Picard refinement evaluates velocities concurrently at
    pre-update estimates and updates states by summing increments from
    the fixed anchor.
    (III) Residual-guided window advance accepts a contiguous prefix
    whose cumulative estimated contribution to final-action deviation
    satisfies the budget at every accepted position.
    With $p=4$, the first budget violation at position 3 yields $s=2$:
    positions 1--2 are accepted, position 2 becomes the anchor,
    updated estimates 3--4 are retained, and new states 5--6 are extrapolated.
    }
    \label{fig:dash}
\end{figure*}

\subsection{Problem Formulation}
\label{sec:problem_formulation}

We consider a pretrained flow-based WAM with joint velocity field
$f_\theta=(f_\theta^v,f_\theta^a)$, conditioned on visual observations,
proprioception, and a language instruction, collectively denoted $c$.
The sampling state $\mathbf{X}_i=(\mathbf{V}_i,\mathbf{A}_i)$ contains
future-video latents and an action-chunk representation at noise levels
$\boldsymbol{\tau}_i=(\tau_i^v,\tau_i^a)$.
Here, $i=0,\ldots,T$ indexes denoising positions: each $\mathbf{A}_i$
represents the same complete action chunk at a different noise level.
Starting from Gaussian noise $\mathbf{X}_0$, sequential Euler sampling
follows a fixed schedule from
$\boldsymbol{\tau}_0=(1,1)$ to $\boldsymbol{\tau}_T=(0,0)$:
\begin{equation}
\begin{aligned}
\mathbf{X}_i^*
&=G_i(\mathbf{X}_{i-1}^*,c),
\qquad \mathbf{X}_0^*=\mathbf{X}_0,\\
[G_i(\mathbf{X},c)]^m
&=\mathbf{X}^m+\Delta\tau_{i-1}^m
f_\theta^m(\mathbf{X},\boldsymbol{\tau}_{i-1},c),
\end{aligned}
\label{eq:sequential_euler}
\end{equation}
where $m\in\{v,a\}$ indexes the modality,
$\mathbf{X}^v=\mathbf{V}$, $\mathbf{X}^a=\mathbf{A}$, and
$\Delta\tau_{i-1}^m=\tau_i^m-\tau_{i-1}^m$.
For fixed initial noise, conditioning, and schedule,
$\{\mathbf{X}_i^*\}_{i=0}^T$ defines our \textit{sequential reference};
$\mathbf{A}_T^*$ is its final action-chunk representation.

Each sequential model evaluation requires the state produced by the
preceding update. DASH reduces this sequential dependency by maintaining
estimates of multiple denoising states. At refinement round $k$,
velocity predictions use the available estimates
$\mathbf{X}_i^{(k)}$, allowing model evaluations at different positions
to run concurrently. Their outputs are then combined to update the
trajectory estimates.

To process the trajectory incrementally, DASH maintains an accepted
prefix ending at position $b$, initially $b=0$, and a window of candidate
positions $b+1,\ldots,b+w$, where $w=\min(p,T-b)$ and $p$ is the maximum
window size. Accepted states remain fixed, and the last accepted state
$\mathbf{X}_b$ serves as the \textit{anchor} for subsequent updates.
Each round comprises three stages (Figure~\ref{fig:dash}).
Anchor-velocity extrapolation initializes newly entering positions using
one joint velocity prediction at the anchor
(Section~\ref{sec:ave}).
Parallel Picard refinement updates the candidate states from this fixed
anchor using concurrent velocity evaluations
(Section~\ref{sec:picard_refinement}).
Residual-guided window advance accepts a contiguous prefix according to
its estimated cumulative contribution to final-action deviation
(Section~\ref{sec:window_advance}).
The last newly accepted state becomes the next anchor; updated but
unaccepted estimates are retained, and new positions enter the window.
This process repeats until position $T$ is accepted.
We aim to reduce latency by trading additional model evaluations for
lower sequential depth, while limiting deviation from $\mathbf{A}_T^*$.

\subsection{Anchor-Velocity Extrapolation}
\label{sec:ave}

Parallel refinement requires initial estimates of the candidate states.
Computing these states through sequential model evaluations would retain
the dependency chain we seek to reduce. Instead, anchor-velocity
extrapolation (AVE) initializes newly entering positions using one joint
velocity prediction at the last accepted state. Previously refined
estimates within the current window are retained.

At refinement round $k$, let $r$ denote the rightmost available position
before initialization. Initially, $r=b=0$; after window advancement,
$r$ is the last retained position, or the anchor if no candidate estimates
remain. We obtain the joint anchor velocity
$\mathbf{u}_b^{(k)}
=f_\theta(\mathbf{X}_b^{(k)},\boldsymbol{\tau}_b,c)$
and initialize each new position $i=r+1,\ldots,b+w$ as
\begin{equation}
\begin{aligned}
\mathbf{V}_i^{(k)}
&=\mathbf{V}_r^{(k)}
+(\tau_i^v-\tau_r^v)\mathbf{u}_b^{v,(k)},\\
\mathbf{A}_i^{(k)}
&=\mathbf{A}_r^{(k)}
+(\tau_i^a-\tau_r^a)\mathbf{u}_b^{a,(k)}.
\end{aligned}
\label{eq:anchor_velocity_extrapolation}
\end{equation}
Here, $\mathbf{u}_b^{v,(k)}$ and $\mathbf{u}_b^{a,(k)}$ are the video
and action components of the same joint model prediction.
The extrapolation extends the trajectory from its rightmost available
state while holding the anchor velocity constant across the new positions.
All new estimates therefore require only state arithmetic after obtaining
this single prediction, rather than a sequence of WAM evaluations.

AVE provides an inexpensive initial approximation of the denoising trajectory
that incorporates the model's predicted local direction of change in both
modalities. These estimates are subsequently refined using velocity
predictions at their own states and noise levels
(Section~\ref{sec:picard_refinement}).
Initialization itself does not accept any candidate states; acceptance and anchor
advancement are determined by the residual-guided rule described in
Section~\ref{sec:window_advance}.

\subsection{Parallel Picard Refinement}
\label{sec:picard_refinement}

After AVE initializes newly entering positions, we refine the window
estimates using a Picard update anchored at $\mathbf{X}_b^{(k)}$.
Summing the sequential Euler increments from the anchor gives a cumulative
equation for each candidate state. Picard refinement evaluates these
increments using the available pre-update estimates, allowing multiple
positions to be processed concurrently.

Specifically, updating positions $b+1,\ldots,b+w$ requires velocity
predictions at their predecessor positions $i=b,\ldots,b+w-1$.
Extending the anchor-velocity notation from Section~\ref{sec:ave},
we write
$\mathbf{u}_i^{(k)}
=f_\theta(\mathbf{X}_i^{(k)},\boldsymbol{\tau}_i,c)$.
All inputs $\mathbf{X}_i^{(k)}$ are available before the
evaluations begin, so no prediction needs to wait for a newly updated
predecessor. The anchor prediction from AVE is reused when
its state, noise levels, and conditioning are unchanged; the remaining
predictions are evaluated concurrently.

Once the predictions are available, we assemble the updated states
through prefix sums:
\begin{equation}
\begin{aligned}
\mathbf{V}_{b+j}^{(k+1)}
&=\mathbf{V}_b^{(k)}
+\sum_{i=b}^{b+j-1}\Delta\tau_i^v
\mathbf{u}_i^{v,(k)},\\
\mathbf{A}_{b+j}^{(k+1)}
&=\mathbf{A}_b^{(k)}
+\sum_{i=b}^{b+j-1}\Delta\tau_i^a
\mathbf{u}_i^{a,(k)},
\end{aligned}
\label{eq:parallel_picard_update}
\end{equation}
where $j=1,\ldots,w$,
$\Delta\tau_i^m=\tau_{i+1}^m-\tau_i^m$, and
$\mathbf{u}_i^{v,(k)}$ and $\mathbf{u}_i^{a,(k)}$ are the two components
of the joint velocity prediction.
The anchor remains fixed,
$\mathbf{X}_b^{(k+1)}=\mathbf{X}_b^{(k)}$.
Prefix sums require only state arithmetic and no further model
evaluations. At a fixed point, subtracting adjacent updates
recovers the sequential Euler recurrence from the anchor.

The updated states may still be inconsistent with Euler updates from
their updated predecessors, because the velocities were evaluated on
pre-update estimates. The next stage estimates the contribution of these
inconsistencies to final-action deviation and determines which contiguous
prefix to accept (Section~\ref{sec:window_advance}).

\subsection{Residual-Guided Window Advance}
\label{sec:window_advance}

We determine which updated states to accept by estimating how their
local sampling inconsistencies affect the final action chunk.
The contribution scores guide acceptance of a contiguous
prefix under a cumulative budget.

\noindent\textbf{Residual Contribution Estimation.}
Because parallel refinement uses pre-update velocity predictions,
the updated states may not satisfy the Euler recurrence with their
updated predecessors. We define this local inconsistency as
\begin{equation}
\mathbf{d}_i^{(k+1)}
=
\mathbf{X}_i^{(k+1)}
-
G_i(\mathbf{X}_{i-1}^{(k+1)},c),
\label{eq:local_equation_residual}
\end{equation}
for $i=b+1,\ldots,b+w$, where $G_i$ is defined in
\myeqref{eq:sequential_euler}.
This residual measures disagreement with the local sampling equation,
rather than deviation from the unknown sequential reference.
Subtracting adjacent Picard updates shows that it equals the step-scaled
velocity difference between the pre-update and updated predecessors
(Appendix~\ref{app:dash-progress}, Lemma~\ref{lem:dash-residual}).
Direct evaluation would therefore require additional model predictions
at the updated predecessors. We instead estimate residual magnitudes
from their already available state changes using calibrated sensitivities.

Let
$\widehat{\mathbf{L}}_i
=(\widehat L_i^{mn})_{m,n\in\{v,a\}}$
be a nonnegative matrix of velocity sensitivities at position $i-1$.
Rows index output modalities and columns index input modalities:
$\widehat L_i^{mn}$ estimates the change in predicted velocity for
modality $m$ per unit change in input modality $n$.
We use normalized RMS for video latents and a maximum norm over action
chunk positions and dimensions with fixed per-dimension scaling
(Appendix~\ref{sec:dash-setup}, \myeqref{eq:dash-norms}).
Incorporating the sampling step sizes gives
\begin{equation}
\mathbf{K}_i
=
\operatorname{diag}\big(
|\Delta\tau_{i-1}^v|,
|\Delta\tau_{i-1}^a|
\big)\widehat{\mathbf{L}}_i.
\label{eq:step_scaled_sensitivity}
\end{equation}
Multiplying $\mathbf{K}_i$ by the video and action predecessor-change
magnitudes gives estimates of the corresponding local residual magnitudes.

These local residuals can influence the final action through subsequent
denoising steps. We estimate propagation through step $\ell$ using
$\mathbf{I}_2+\mathbf{K}_\ell$, where the identity accounts for the
carried state error and $\mathbf{K}_\ell$ accounts for the resulting
change in the velocity increment.
Combining local sensitivity with subsequent propagation yields
\begin{equation}
[\gamma_i^v,\gamma_i^a]
=
[0,1](\mathbf{I}_2+\mathbf{K}_T)
\cdots
(\mathbf{I}_2+\mathbf{K}_{i+1})\mathbf{K}_i.
\label{eq:terminal_action_weights}
\end{equation}
The rightmost factor estimates the local residual, the remaining factors
propagate its influence through subsequent steps, and $[0,1]$ selects
the terminal action component.
At $i=T$, the propagation product is empty, giving
$[\gamma_T^v,\gamma_T^a]=[0,1]\mathbf{K}_T$.
The off-diagonal sensitivities account for cross-modal effects,
including the influence of video inconsistencies on later action predictions.

We then compute the terminal-action contribution score
\begin{equation}
\begin{aligned}
\eta_i^{(k+1)}
={}&\gamma_i^v
\left\|
\mathbf{V}_{i-1}^{(k+1)}-\mathbf{V}_{i-1}^{(k)}
\right\|_v\\
&+\gamma_i^a
\left\|
\mathbf{A}_{i-1}^{(k+1)}-\mathbf{A}_{i-1}^{(k)}
\right\|_a.
\end{aligned}
\label{eq:terminal_action_contribution}
\end{equation}
Thus, $\eta_i^{(k+1)}$ estimates the influence of the local residual
$\mathbf{d}_i^{(k+1)}$ on the final action chunk, combining residual
magnitude estimation and downstream propagation.
The sensitivity matrices are calibrated offline with fixed model
parameters (Appendix~\ref{sec:add_exp}), and the weights are precomputed
for the sampling schedule.
Online scoring therefore requires no additional model evaluations.

\noindent\textbf{Cumulative Acceptance and Advancement.}
We inspect candidate positions from left to right and accept a contiguous
prefix, stopping before the first cumulative budget violation.
Let $C_b$ denote the contribution accumulated at the current anchor,
initially $C_0=0$.
Previously accepted contributions remain included so that window
advancement does not reset the budget.

We allocate a total contribution budget $\varepsilon_A\geq0$ linearly
by global denoising position, assigning position $i$ an allowance
$\varepsilon_A i/T$.
The accepted prefix has the largest length $s\in\{0,\ldots,w\}$ such that
\begin{equation}
C_b+\sum_{i=b+1}^{b+j}\eta_i^{(k+1)}
\leq
\varepsilon_A\frac{b+j}{T}
\label{eq:adaptive_stride}
\end{equation}
holds for every $j=1,\ldots,s$.
If all candidates pass, $s=w$.
This cumulative rule allows later positions to use the available allowance
left unused by earlier positions while checking every intermediate
prefix individually.

After acceptance, we set
$C_{b+s}=C_b+\sum_{i=b+1}^{b+s}\eta_i^{(k+1)}$
and move the anchor to $\mathbf{X}_{b+s}^{(k+1)}$.
Accepted states and their recorded contributions remain fixed.
Updated but unaccepted estimates are retained for subsequent refinement;
their scores are recomputed and added to the accumulated contribution
only upon acceptance. AVE initializes the newly entering positions.

In exact arithmetic, the fixed anchor gives
$\eta_{b+1}^{(k+1)}=0$.
Together with $C_b\leq\varepsilon_A b/T$, this ensures $s\geq1$.
The process therefore reaches $T$ within at most $T$ rounds and
maintains $C_T\leq\varepsilon_A$
(Appendix~\ref{app:dash-progress}, Lemma~\ref{lem:dash-progress}).
Under valid sensitivity upper bounds and exact arithmetic, $C_T$
also bounds final-action deviation from the sequential reference
(Appendix~\ref{sec:dash-trajectory}, Theorem~\ref{thm:dash-action}).
Finite-data calibration does not certify these upper bounds, so the
scores serve as empirical indicators rather than certified error
guarantees. No separate constraint is imposed on the final video.

%% file: sec/4_experiment.tex
\section{Experiments}
\label{sec:experiments}
\input{tables/robotwin_tab}
\subsection{Simulation Evaluation}
\label{sec:simulation}
\noindent\textbf{Baselines and Setup.}
We evaluate \modelname{} on RoboTwin 2.0~\citep{chen2025robotwin}
using Motus~\citep{bi2026motus},
Efficient-WAM~\citep{li2026efficient},
X-WAM~\citep{guo2026unified}, and
ImageWAM-4B~\citep{zhang2026imagewam}.
Following \citet{bi2026motus}, models are trained on 2,500 clean
and 25,000 domain-randomized demonstrations, varying backgrounds,
clutter, table height, and lighting.
For each model, we compare \modelnamenc{} with
ParaSolver~\citep{lu2025parasolver}, a prior state-of-the-art
parallel sampling method, and two sequential acceleration methods:
TeaCache~\citep{liu2025timestep}, which adaptively reuses cached
intermediate outputs, and DPM-Solver++~\citep{lu2025dpm},
a high-order ODE solver for efficient few-step sampling.
Each model's original sequential sampler is the reference baseline.
All inference uses NVIDIA L40S GPUs.
The original sampler, TeaCache~\citep{liu2025timestep}, and
DPM-Solver++~\citep{lu2025dpm} each use one GPU.
For comparison at equal GPU counts,
ParaSolver~\citep{lu2025parasolver} and \modelnamenc{} each use five.
\modelnamenc{} supports other GPU counts
(Section~\ref{sec:ablation}).
We conduct 100 trials per task in clean and randomized settings,
reporting mean success rate across tasks (\%) $\uparrow$,
closed-loop inference latency (ms/chunk) $\downarrow$, and speedup
over the original single-GPU sampler $\uparrow$.
To assess whether offline-calibrated acceptance remains effective
under distribution shift, we additionally evaluate
Cosmos Policy~\citep{kim2026cosmos},
PrismWAM~\citep{xin2026prismwam}, and
ImageWAM-4B~\citep{zhang2026imagewam}
on LIBERO-Plus~\citep{fei2025libero}, covering perturbations to camera
viewpoints, robot initial states, language instructions, lighting,
backgrounds, sensor noise, and object layouts.
\vspace{0.2cm}

\noindent\textbf{Results.}
On RoboTwin 2.0~\citep{chen2025robotwin}
(Table~\ref{tab:robotwin}), \modelnamenc{} achieves
$1.89$--$2.66\times$ speedups, outperforming
TeaCache~\citep{liu2025timestep},
DPM-Solver++~\citep{lu2025dpm}, and
ParaSolver~\citep{lu2025parasolver} in both latency and success rate
across all evaluated model--setting combinations.
Success-rate decreases from original sequential sampling are at most
$0.5$ percentage points, while gains over DPM-Solver++ range from
$3.6$ to $4.8$ percentage points.

On LIBERO-Plus~\citep{fei2025libero}
(Table~\ref{tab:libero_plus}), \modelnamenc{} achieves
$1.75$--$2.04\times$ speedups and improves average success rates
by $1.0$--$2.4$ percentage points over original sequential sampling.
It also reduces latency relative to DPM-Solver++~\citep{lu2025dpm}
while improving average success rates by $3.9$--$4.7$ percentage points,
supporting a favorable performance--latency trade-off under
the evaluated distribution shifts.
\input{tables/ave_ablation}

\subsection{Real-World Evaluation}
\noindent\textbf{Baselines and Setup.}
We use an AgileX PiPER platform (Appendix~\ref{sec:app_real_world}) with
two 6-DoF arms, each with a two-finger gripper, and three RealSense
D435i cameras, two wrist-mounted and one head-mounted.
As shown in Figure~\ref{fig:setting}, we evaluate three tasks of
increasing difficulty: \textit{Place a Cube into a Plate},
\textit{Place a Can on a Round Target}, and \textit{Fold a Towel}.
We select three representative models evaluated in simulation:
Motus~\citep{bi2026motus}, Efficient-WAM~\citep{li2026efficient},
and Cosmos Policy~\citep{kim2026cosmos}.
Using each model's original sequential sampler as the baseline,
we compare \modelnamenc{} with TeaCache~\citep{liu2025timestep},
an efficient caching-based sequential accelerator, and
ParaSolver~\citep{lu2025parasolver}, a prior state-of-the-art
parallel sampler.
Real-world inference follows the GPU allocation in
Section~\ref{sec:simulation}.
Per task, we collect 100 demonstrations and fine-tune each policy
for 20k steps. Each model--method combination is evaluated over
20 trials per task.
\input{tables/budget_value_ablation}
\vspace{0.2cm}

\noindent\textbf{Results.}
Table~\ref{tab:three_tasks} shows that \modelnamenc{} maintains competitive performance while reducing latency across three real-world tasks. On towel folding, it matches Motus~\citep{bi2026motus} under sequential inference at $35\%$ success and improves Efficient-WAM~\citep{li2026efficient} from $30\%$ to $40\%$, with respective speedups of $1.71\times$ and $2.21\times$ using average latency across tasks. For Cosmos Policy~\citep{kim2026cosmos}, latency falls from 1473 to 692\,ms, while success rates remain within 5 percentage points of sequential inference. Compared with TeaCache~\citep{liu2025timestep} and ParaSolver~\citep{lu2025parasolver}, \modelnamenc{} achieves lower latency for every model and equal or higher success rates on every task, supporting its effectiveness in real-world deployment.
\input{tables/libero_tab}
\subsection{Ablation Studies}
\label{sec:ablation}
\textbf{Q1: Does anchor-velocity extrapolation improve sampling efficiency?}
Informative initialization may reduce refinement, but obtaining the anchor velocity may require an additional model evaluation. We test whether anchor-velocity extrapolation (AVE) reduces overall latency and whether video extrapolation adds value beyond action extrapolation. We compare \textit{constant initialization}, which copies the rightmost retained joint state to new positions; \textit{action-only AVE}, which extrapolates actions using the anchor's action velocity and copies the rightmost retained video state; and \textit{joint AVE}, which extrapolates both modalities using the anchor's joint velocity. All variants retain previously refined states and use identical sampling schedules, Picard updates, and verification settings, with window size $p=5$.
\input{tables/window_size}
We evaluate Motus~\citep{bi2026motus} on RoboTwin 2.0~\citep{chen2025robotwin} under the randomized setting, reporting task-averaged success rate (SR), end-to-end inference latency including anchor evaluations, and speedup over sequential inference. Table~\ref{tab:ave} shows similar success rates and latencies for constant initialization and action-only AVE, suggesting limited benefit from action extrapolation alone in this setting. Joint AVE reduces latency by 25.5\% relative to action-only AVE and improves SR by 3.0 percentage points, achieving a $1.93\times$ speedup over sequential inference. These results favor joint extrapolation for its performance--latency trade-off.

\noindent\textbf{Q2: How does the contribution budget $\varepsilon_A$ affect speed and task success?}
A larger contribution budget $\varepsilon_A$ can allow longer accepted
prefixes and fewer refinement rounds, at the cost of tolerating greater
estimated inconsistency.
For this ablation, we use window size $p=5$ and $G=5$ GPUs,
varying $\varepsilon_A \in \{0.25,0.5,1,2\}\varepsilon_0$
while keeping other settings unchanged.
Here, $\varepsilon_0$ is the default budget.
We report SR, end-to-end inference latency, and NFE/GPU on
RoboTwin 2.0 under the randomized setting.
NFE/GPU denotes the total number of joint-state velocity-field
evaluations per action chunk, including additional anchor evaluations,
divided by the allocated GPU count.

As shown in Table~\ref{tab:budget_value}, increasing $\varepsilon_A$
from $0.25\varepsilon_0$ to $\varepsilon_0$ reduces NFE/GPU from
4.43 to 3.63 and latency from 1358 to 949\,ms, while SR ranges
from 87.2\% to 88.3\%.
At $2\varepsilon_0$, NFE/GPU falls to 3.23, but latency improves
by only 2.5\% and SR drops to 85.6\%.
These results favor the default budget for balancing latency
and task success.
\input{tables/real_tab}
\input{tables/real_exp}

\noindent\textbf{Q3: How do window size and GPU count affect efficiency?}
The window size $p$ sets the maximum number of denoising positions
refined concurrently in each Picard round.
A larger window can permit greater advancement under cumulative
budgeting, but evaluating more states can increase per-round cost.
We jointly vary window size and GPU count from 1 to 10,
using $G=p$ while keeping the model, sampling schedule,
and total contribution budget unchanged.
We measure inference latency and task success to assess their
joint performance--resource trade-off.

As shown in Figure~\ref{fig:window}, $p=G=1$ performs sequential
sampling, with latency and SR close to the sequential baseline.
At $p=G=3$, \modelnamenc{} achieves approximately $1.6\times$
acceleration while maintaining SR comparable to the sequential
baseline of $86.8\%$.
Increasing to $p=G=5$ reduces latency to 949\,ms and yields the
highest observed SR of $88.3\%$, achieving a $1.93\times$ speedup.
Larger configurations provide no consistent additional latency
benefit and yield lower SR.
Thus, $p=G=5$ offers a favorable performance--latency trade-off
in this sweep.
Appendix~\ref{sec:app_compute_efficiency} details
model-evaluation overhead and GPU scaling.

%% file: tables/robotwin_tab.tex
\begin{table*}[t!]
    \captionsetup{font=small,position=top,skip=4pt}
    \caption{\textbf{Evaluation on RoboTwin 2.0~\citep{chen2025robotwin}} under clean and randomized settings.
    We report average success rate, closed-loop inference latency, and speedup over sequential inference.
    \colorbox{linecolor1}{\textbf{Best}} and \colorbox{secondbestcolor}{second best} are highlighted per model and setting.}
    \label{tab:robotwin}
    \centering
    
    \small
    \renewcommand{\arraystretch}{0.85}
    \setlength{\tabcolsep}{2.5pt}
    \begin{tabularx}{\linewidth}{@{}l*{6}{>{\centering\arraybackslash}X}@{}}
    \toprule[0.95pt]
    \multirow{2}{*}[-0.5ex]{Method}
    & \multicolumn{3}{c}{\textbf{Clean}}
    & \multicolumn{3}{c}{\textbf{Random}} \\
    \cmidrule(lr){2-4} \cmidrule(lr){5-7}
    & SR (\%) $\uparrow$
    & Latency (ms) $\downarrow$
    & Speedup $\uparrow$
    & SR (\%) $\uparrow$
    & Latency (ms) $\downarrow$
    & Speedup $\uparrow$ \\
    \midrule[0.6pt]
    
    Motus ~\citep{bi2026motus} & \secondbestresult{88.7\%} & 1772 & $1.00\times$ & \secondbestresult{86.8\%} & 1833 & $1.00\times$ \\
    \quad + TeaCache~\citep{liu2025timestep} & 87.4\% & 1295 & $1.37\times$ & 84.8\% & 1348 & $1.36\times$ \\
    \quad + DPM-Solver++~\citep{lu2025dpm} & 84.8\% & \secondbestresult{1029} & \secondbestresult{$1.72\times$} & 83.5\% & \secondbestresult{1054} & \secondbestresult{$1.74\times$} \\
    \quad + ParaSolver~\citep{lu2025parasolver} & 87.2\% & 1237 & $1.43\times$ & 86.3\% & 1246 & $1.47\times$ \\
    \quad \textbf{+ \modelnamenc{} (ours)} & \bestresult{89.5\%} & \bestresult{936} & \bestresult{$1.89\times$} & \bestresult{88.3\%} & \bestresult{949} & \bestresult{$1.93\times$} \\
    \midrule[0.6pt]
    
    Efficient-WAM ~\citep{li2026efficient} & \secondbestresult{86.7\%} & 480 & $1.00\times$ & \secondbestresult{85.7\%} & 490 & $1.00\times$ \\
    \quad + TeaCache~\citep{liu2025timestep} & 84.7\% & 318 & $1.51\times$ & 84.5\% & 313 & $1.57\times$ \\
    \quad + DPM-Solver++~\citep{lu2025dpm} & 82.6\% & \secondbestresult{232} & \secondbestresult{$2.07\times$} & 81.2\% & \secondbestresult{235} & \secondbestresult{$2.09\times$} \\
    \quad + ParaSolver~\citep{lu2025parasolver} & 85.2\% & 352 & $1.36\times$ & 84.2\% & 348 & $1.41\times$ \\
    \quad \textbf{+ \modelnamenc{} (ours)} & \bestresult{87.3\%} & \bestresult{209} & \bestresult{$2.30\times$} & \bestresult{86.0\%} & \bestresult{221} & \bestresult{$2.22\times$} \\
    \midrule[0.6pt]
    
    X-WAM ~\citep{guo2026unified} & \bestresult{90.5\%} & 686 & $1.00\times$ & \secondbestresult{89.9\%} & 695 & $1.00\times$ \\
    \quad + TeaCache~\citep{liu2025timestep} & 90.1\% & 357 & $1.92\times$ & 88.3\% & 384 & $1.81\times$ \\
    \quad + DPM-Solver++~\citep{lu2025dpm} & 86.5\% & \secondbestresult{337} & \secondbestresult{$2.04\times$} & 85.9\% & \secondbestresult{342} & \secondbestresult{$2.03\times$} \\
    \quad + ParaSolver~\citep{lu2025parasolver} & 88.7\% & 483 & $1.42\times$ & 87.5\% & 478 & $1.45\times$ \\
    \quad \textbf{+ \modelnamenc{} (ours)} & \secondbestresult{90.2\%} & \bestresult{258} & \bestresult{$2.66\times$} & \bestresult{90.3\%} & \bestresult{267} & \bestresult{$2.60\times$} \\
    \midrule[0.6pt]
    
    ImageWAM-4B~\citep{zhang2026imagewam} & \bestresult{93.2\%} & 183 & $1.00\times$ & \bestresult{93.6\%} & 191 & $1.00\times$ \\
    \quad + TeaCache~\citep{liu2025timestep} & 92.0\% & 101 & $1.81\times$ & 92.9\% & 107 & $1.79\times$ \\
    \quad + DPM-Solver++~\citep{lu2025dpm} & 88.1\% & \secondbestresult{92} & \secondbestresult{$1.99\times$} & 89.6\% & \secondbestresult{95} & \secondbestresult{$2.01\times$} \\
    \quad + ParaSolver~\citep{lu2025parasolver} & 90.9\% & 133 & $1.38\times$ & 92.2\% & 135 & $1.41\times$ \\
    \quad \textbf{+ \modelnamenc{} (ours)} & \secondbestresult{92.7\%} & \bestresult{76} & \bestresult{$2.41\times$} & \secondbestresult{93.2\%} & \bestresult{79} & \bestresult{$2.42\times$} \\
    \midrule[0.6pt]
    
    \end{tabularx}
    \vspace{-0.2cm}
    \end{table*}

%% file: tables/ave_ablation.tex
\begin{table}[t]
    \centering
    \small
    \setlength{\tabcolsep}{2.5pt}
    \renewcommand{\arraystretch}{0.85}
    \captionsetup{font=small,position=top,skip=4pt}
    \caption{\textbf{Ablation of Anchor-velocity extrapolation}
    on RoboTwin 2.0~\citep{chen2025robotwin}.
    \colorbox{linecolor1}{\textbf{Best}} and \colorbox{secondbestcolor}{second best} are highlighted.}
    \label{tab:ave}

    \begin{tabularx}{\linewidth}{@{}>{\raggedright\arraybackslash}Xccc@{}}
        \toprule[0.95pt]
        Method
        & SR $\uparrow$
        & Latency $\downarrow$
        & Speedup $\uparrow$ \\
        \midrule[0.6pt]

        Motus~\citep{bi2026motus}
        & \secondbestresult{86.8\%} & 1833\,ms & $1.00\times$ \\

        \quad + Constant initialization
        & 84.8\% & 1344\,ms & $1.36\times$ \\

        \quad + Action-only AVE
        & 85.3\% & \secondbestresult{1273\,ms} & \secondbestresult{$1.44\times$} \\

        \quad \textbf{+ Joint AVE (ours)}
        & \bestresult{88.3\%} & \bestresult{949\,ms} & \bestresult{$1.93\times$} \\

        \bottomrule[0.95pt]
    \end{tabularx}
        \vspace{-0.2cm}
\end{table}

%% file: tables/budget_value_ablation.tex
\begin{table}[t]
    \centering
    \small
    \setlength{\tabcolsep}{2pt}
    \renewcommand{\arraystretch}{0.85}
    \captionsetup{font=small,position=top,skip=4pt}
    \caption{\textbf{Ablation of contribution budget $\varepsilon_A$}
    on RoboTwin 2.0~\citep{chen2025robotwin}.
    \colorbox{linecolor1}{\textbf{Best}} and \colorbox{secondbestcolor}{second best} are highlighted.}
    \label{tab:budget_value}

    \begin{tabularx}{\linewidth}{@{}l*{4}{>{\centering\arraybackslash}X}@{}}
        \toprule[0.95pt]
        Budget $\varepsilon_A$
        & SR $\uparrow$
        & \makecell{NFE/GPU\\$\downarrow$}
        & \makecell{Latency\\$\downarrow$}
        & \makecell{Speedup\\$\uparrow$} \\
        \midrule[0.6pt]

        Motus~\citep{bi2026motus}
        & 86.8\% & 10 & 1833\,ms & $1.00\times$ \\

        \multicolumn{1}{c}{$0.25\varepsilon_0$}
        & \secondbestresult{87.8\%} & 4.43 & 1358\,ms & $1.35\times$ \\

        \multicolumn{1}{c}{$0.50\varepsilon_0$}
        & 87.2\% & 4.04 & 1151\,ms & $1.59\times$ \\

        \multicolumn{1}{c}{$\mathbf{1.00}\varepsilon_0$}
        & \bestresult{88.3\%} & \secondbestresult{3.63} & \secondbestresult{949\,ms} & \secondbestresult{$1.93\times$} \\

        \multicolumn{1}{c}{$2.00\varepsilon_0$}
        & 85.6\% & \bestresult{3.23} & \bestresult{925\,ms} & \bestresult{$1.98\times$} \\

        \bottomrule[0.95pt]
    \end{tabularx}
        \vspace{-0.2cm}
\end{table}

%% file: tables/libero_tab.tex
\begin{table*}[t!]
    \captionsetup{font=small,position=top,skip=4pt}
    \caption{\textbf{Evaluation on LIBERO-Plus~\citep{fei2025libero}.}
    We report success rates across seven perturbation categories,
    average success rate, closed-loop inference latency, and speedup
    over the original policy.
    \colorbox{linecolor1}{\textbf{Best}} and \colorbox{secondbestcolor}{second best} are highlighted per model and setting.}
    \label{tab:libero_plus}
    \centering
    \small
    \renewcommand{\arraystretch}{0.95}
    \setlength{\tabcolsep}{3pt}
    \begin{tabularx}{\linewidth}{
        @{}l*{9}{>{\centering\arraybackslash}X}c@{}
    }
    \toprule[0.95pt]
    \multirow{2}{*}[-0.5ex]{Method}
    & \multicolumn{8}{c}{\textbf{SR (\%)} $\uparrow$}
    & \multirow{2}{*}[-0.5ex]{%
        \shortstack{Latency\\(ms) $\downarrow$}}
    & \multirow{2}{*}[-0.5ex]{Speedup $\uparrow$} \\
    \cmidrule(lr){2-9}
    & Camera
    & Robot
    & Lang.
    & Light
    & BG
    & Noise
    & Layout
    & Avg.
    &
    & \\
    \midrule[0.6pt]
    
    Cosmos Policy~\citep{kim2026cosmos}
    & \secondbestresult{79.2\%} & \bestresult{62.5\%} & 87.5\% & 95.8\% & 80.9\% & \bestresult{95.8\%} & 75.0\% & 82.4\% & 607 & $1.00\times$ \\
    \quad + TeaCache~\citep{liu2025timestep}
    & 78.8\% & 58.3\% & 82.2\% & 95.4\% & 86.5\% & 95.3\% & 76.0\% & 81.8\% & \secondbestresult{454} & \secondbestresult{$1.34\times$} \\
    \quad + DPM-Solver++~\citep{lu2025dpm}
    & 76.1\% & 60.8\% & \secondbestresult{82.8\%} & 93.5\% & 76.2\% & 94.9\% & 79.4\% & 80.5\% & 590 & $1.03\times$ \\
    \quad + ParaSolver~\citep{lu2025parasolver}
    & 75.6\% & 59.8\% & 80.7\% & \bestresult{98.5\%} & \secondbestresult{88.1\%} & 95.3\% & \bestresult{87.6\%} & \secondbestresult{83.7\%} & 883 & $0.69\times$ \\
    \quad \textbf{+ \modelnamenc{} (ours)}
    & \bestresult{79.6\%} & \secondbestresult{61.4\%} & \bestresult{87.5\%} & \secondbestresult{96.9\%} & \bestresult{88.3\%} & \secondbestresult{95.6\%} & \secondbestresult{84.1\%} & \bestresult{84.8\%} & \bestresult{342} & \bestresult{$1.77\times$} \\
    \midrule[0.6pt]
    
    PrismWAM~\citep{xin2026prismwam}
    & 60.6\% & 67.6\% & \secondbestresult{92.1\%} & \bestresult{99.7\%} & \bestresult{99.6\%} & 67.5\% & \secondbestresult{81.7\%} & 81.3\% & 761 & $1.00\times$ \\
    \quad + TeaCache~\citep{liu2025timestep}
    & \secondbestresult{62.1\%} & 70.6\% & 91.6\% & 98.5\% & \secondbestresult{99.4\%} & \secondbestresult{68.8\%} & \bestresult{83.2\%} & \secondbestresult{82.0\%} & 553 & $1.38\times$ \\
    \quad + DPM-Solver++~\citep{lu2025dpm}
    & 56.6\% & \secondbestresult{72.3\%} & 88.5\% & 97.2\% & 97.6\% & 65.6\% & 74.1\% & 78.8\% & \secondbestresult{531} & \secondbestresult{$1.43\times$} \\
    \quad + ParaSolver~\citep{lu2025parasolver}
    & 58.5\% & 67.6\% & 88.2\% & \secondbestresult{99.5\%} & 99.0\% & 62.1\% & 79.6\% & 79.2\% & 615 & $1.24\times$ \\
    \quad \textbf{+ \modelnamenc{} (ours)}
    & \bestresult{66.7\%} & \bestresult{74.5\%} & \bestresult{93.8\%} & 99.2\% & 99.2\% & \bestresult{70.7\%} & 80.5\% & \bestresult{83.5\%} & \bestresult{434} & \bestresult{$1.75\times$} \\
    \midrule[0.6pt]
    
    ImageWAM-4B~\citep{zhang2026imagewam}
    & \secondbestresult{77.1\%} & \secondbestresult{48.4\%} & \secondbestresult{86.6\%} & 95.0\% & \secondbestresult{81.2\%} & 91.6\% & \secondbestresult{80.2\%} & 80.0\% & 186 & $1.00\times$ \\
    \quad + TeaCache~\citep{liu2025timestep}
    & 76.6\% & 46.3\% & 89.6\% & \secondbestresult{96.8\%} & 80.5\% & \secondbestresult{92.9\%} & 80.5\% & \secondbestresult{80.5\%} & 132 & $1.41\times$ \\
    \quad + DPM-Solver++~\citep{lu2025dpm}
    & 76.0\% & 42.3\% & 86.1\% & 93.2\% & 76.5\% & 91.2\% & 74.5\% & 77.1\% & \secondbestresult{93} & \secondbestresult{$2.00\times$} \\
    \quad + ParaSolver~\citep{lu2025parasolver}
    & 72.2\% & \bestresult{48.8\%} & 86.3\% & \bestresult{98.4\%} & 81.0\% & 92.0\% & 76.8\% & 79.4\% & 151 & $1.23\times$ \\
    \quad \textbf{+ \modelnamenc{} (ours)}
    & \bestresult{77.3\%} & 47.4\% & \bestresult{89.6\%} & 95.7\% & \bestresult{83.5\%} & \bestresult{93.2\%} & \bestresult{80.5\%} & \bestresult{81.0\%} & \bestresult{91} & \bestresult{$2.04\times$} \\
    
    \bottomrule[0.95pt]
    \end{tabularx}
    \vspace{-0.2cm}
    \end{table*}

%% file: tables/window_size.tex
\begin{figure}[t]
    \centering
    \includegraphics[
        width=0.98\linewidth,
        trim={0pt 12pt 0pt 0pt},
        clip
    ]{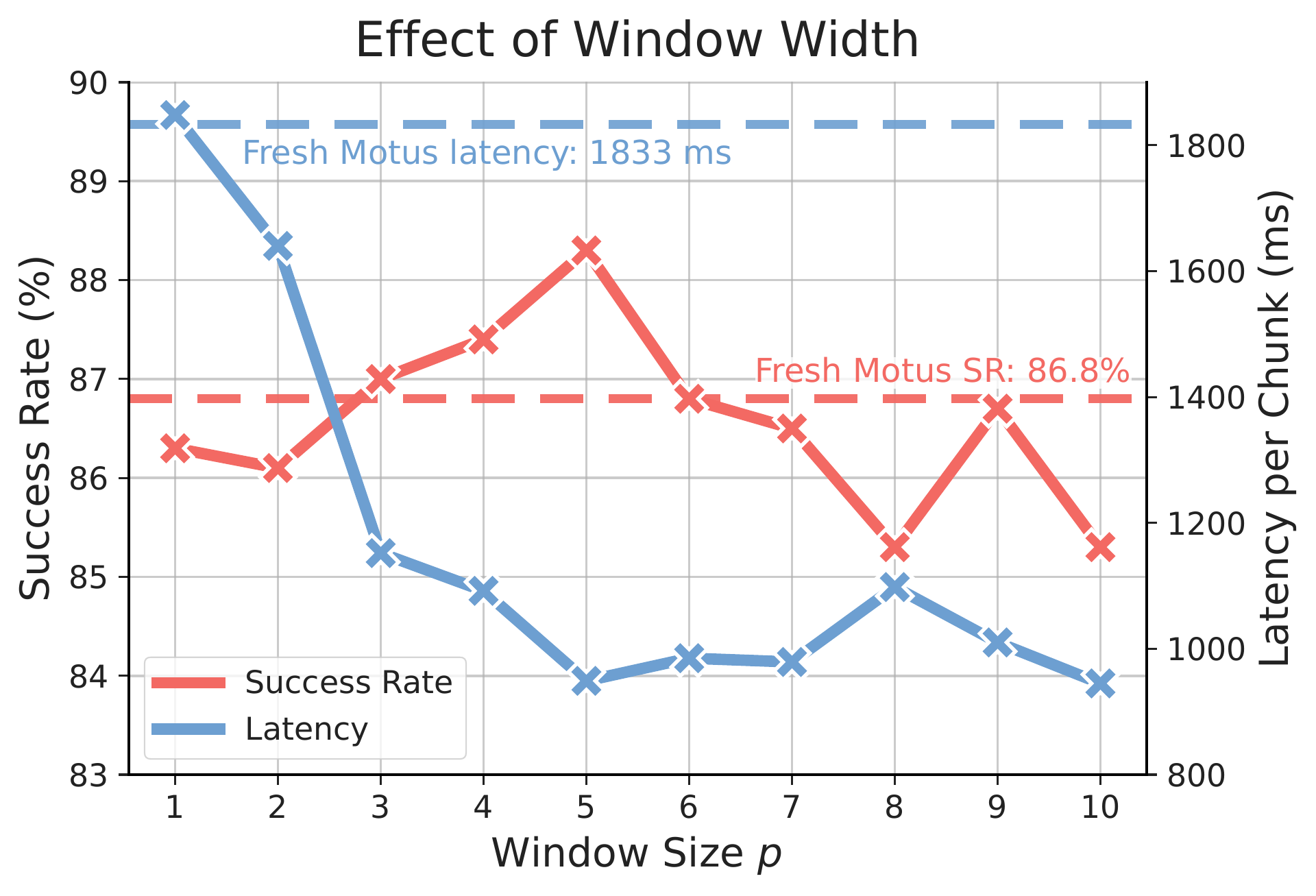}
    \captionsetup{font=small,skip=0pt,width=0.95\linewidth}
    \caption{\textbf{Effect of window width $p$}
    on RoboTwin 2.0 under the randomized setting.}
    \label{fig:window}
    \vspace{-0.3cm}
\end{figure}

%% file: tables/real_tab.tex
\begin{table*}[t!]
\centering
\small
\renewcommand{\arraystretch}{0.85}
\setlength{\tabcolsep}{2.5pt}
\captionsetup{font=small,position=top,skip=4pt}
\caption{\textbf{Evaluation on three real-world tasks of increasing difficulty.}
We report per-task success rates (SR), average closed-loop inference latency, and speedup over sequential inference.
\colorbox{linecolor1}{\textbf{Best}} and \colorbox{secondbestcolor}{second best} are highlighted per model and setting.}
\label{tab:three_tasks}
\begin{tabularx}{\linewidth}{@{}l*{5}{>{\centering\arraybackslash}X}@{}}
\toprule[0.95pt]
\multirow{2}{*}[-0.5ex]{Method}
& \multicolumn{3}{c}{\textbf{Success Rate (\%) $\uparrow$}}
& \multicolumn{2}{c}{\textbf{Inference Efficiency}} \\
\cmidrule(lr){2-4}
\cmidrule(lr){5-6}
& Cube into Plate
& Can on Round Target
& Fold Towel
& \mbox{Latency (ms) $\downarrow$}
& Speedup $\uparrow$ \\
\midrule[0.6pt]

Motus~\citep{bi2026motus}
& \bestresult{95.0\%} & \secondbestresult{65.0\%} & 35.0\% & 3264 & $1.00\times$ \\
\quad + TeaCache~\citep{liu2025timestep}
& 75.0\% & 55.0\% & 20.0\% & \secondbestresult{2458} & \secondbestresult{$1.33\times$} \\
\quad + ParaSolver~\citep{lu2025parasolver}
& 80.0\% & 55.0\% & \secondbestresult{25.0\%} & 2915 & $1.12\times$ \\
\quad \textbf{+ \modelnamenc{} (ours)}
& \secondbestresult{90.0\%} & \bestresult{70.0\%} & \bestresult{35.0\%} & \bestresult{1914} & \bestresult{$1.71\times$} \\
\midrule[0.6pt]

Efficient-WAM~\citep{li2026efficient}
& \secondbestresult{90.0\%} & \bestresult{75.0\%} & \secondbestresult{30.0\%} & 461 & $1.00\times$ \\
\quad + TeaCache~\citep{liu2025timestep}
& 80.0\% & 60.0\% & 25.0\% & 389 & $1.19\times$ \\
\quad + ParaSolver~\citep{lu2025parasolver}
& 80.0\% & 55.0\% & 10.0\% & \secondbestresult{352} & \secondbestresult{$1.31\times$} \\
\quad \textbf{+ \modelnamenc{} (ours)}
& \bestresult{95.0\%} & \secondbestresult{70.0\%} & \bestresult{40.0\%} & \bestresult{209} & \bestresult{$2.21\times$} \\
\midrule[0.6pt]

Cosmos Policy~\citep{kim2026cosmos}
& 100.0\% & \bestresult{95.0\%} & \bestresult{75.0\%} & 1473 & $1.00\times$ \\
\quad + TeaCache~\citep{liu2025timestep}
& \secondbestresult{90.0\%} & 80.0\% & 50.0\% & 1216 & $1.21\times$ \\
\quad + ParaSolver~\citep{lu2025parasolver}
& 100.0\% & 90.0\% & 65.0\% & \secondbestresult{950} & \secondbestresult{$1.55\times$} \\
\quad \textbf{+ \modelnamenc{} (ours)}
& \bestresult{100.0\%} & \secondbestresult{90.0\%} & \secondbestresult{70.0\%} & \bestresult{692} & \bestresult{$2.13\times$} \\
\bottomrule[0.95pt]
\end{tabularx}
\end{table*}

%% file: tables/real_exp.tex
\begin{figure*}[t]
    \centering
    \includegraphics[width=0.97\textwidth]{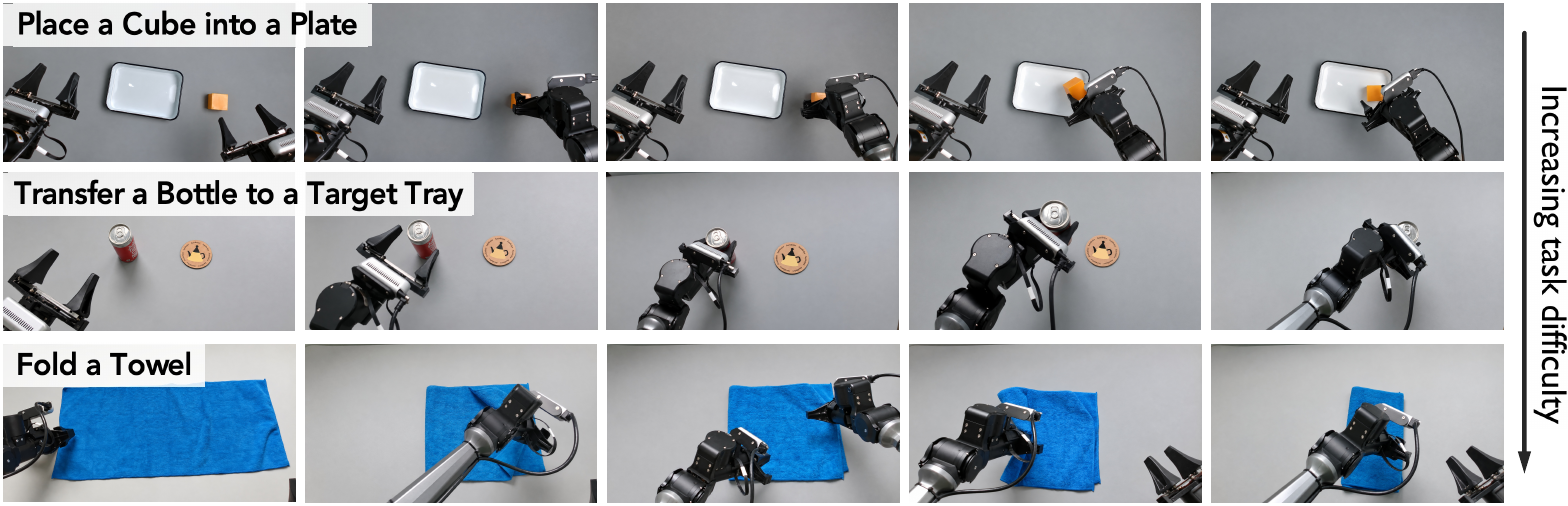}
    \captionsetup{font=small}
    \vspace{-0.3cm}
    \caption{\textbf{Real-world manipulation tasks}, with difficulty increasing from top to bottom.}
    \label{fig:setting}
\end{figure*}

%% file: sec/6_qualitative.tex
\section{Qualitative Results}
\label{sec:qualitative_main}

We examine predicted videos and action trajectories using Motus~\citep{bi2026motus} on RoboTwin 2.0~\citep{chen2025robotwin}. We compare sequential sampling (Fresh, labeled \textit{baseline} in the figures), TeaCache~\citep{liu2025timestep} (threshold $=0.2$), ParaSolver~\citep{lu2025parasolver} ($\tau=0.1$), DPM-Solver++~\citep{lu2025dpm}, and \modelname{} ($\varepsilon_A=1.0\varepsilon_0$) under matched observations and initial noise. Predicted frames are aligned by future time index. Using only Fresh, we select the two arm joints with the largest command ranges across both arms and the gripper with the larger range. Ranges cover the current observed state and predicted action chunk, and identical dimensions are displayed for all methods.

We present visualizations for four tasks in Appendix~\ref{sec:qualitative_appendix}. All four acceleration methods produce future frames visually similar to Fresh, although visual similarity alone does not establish action agreement. The selected arm-joint trajectories largely overlap, with clearer differences in gripper commands. In the displayed gripper trajectories, \modelname{} generally follows the sequential reference more closely than TeaCache~\citep{liu2025timestep}, ParaSolver~\citep{lu2025parasolver}, and DPM-Solver++~\citep{lu2025dpm}. These observations suggest reference-action fidelity in the displayed dimensions, without implying full-chunk agreement or improved task success.

%% file: sec/5_conclusion.tex
\section{Conclusion}
In this paper, we presented \modelname{}, a training-free parallel sampling framework that reduces sequential evaluation depth in pretrained WAMs at test time without modifying their architectures or parameters. It initializes denoising states through joint video--action anchor-velocity extrapolation and refines multiple positions concurrently through Picard iteration. Its action-aware acceptance criterion estimates the contributions of video and action sampling inconsistencies to final-action deviation, accepting contiguous prefixes under a cumulative budget. Experiments across WAMs show wall-clock speedups over sequential sampling of $1.89$--$2.66\times$ on RoboTwin 2.0, $1.75$--$2.04\times$ on LIBERO-Plus, and $1.71$--$2.21\times$ based on average inference latency across three real-world tasks, while maintaining competitive task success rates.

%% file: sec/X_suppl.tex
\clearpage
\maketitlesupplementary

\section{Implementation Details.}
\label{sec:impliment}
We implement \modelnamenc{} in PyTorch on NVIDIA L40S GPUs,
using a persistent, one-process-per-GPU producer--consumer
execution scheme with PyTorch Distributed and NCCL.
GPU count is configurable, with comparison settings specified
in Section~\ref{sec:simulation}.
For parallel Picard iteration, we use a default window size
of $p=5$ and a total terminal-action contribution budget
of $\varepsilon_A=1.0$ for cumulative verification.\looseness-1

\section{Real-World Evaluation Details}
\label{sec:app_real_world}

\noindent\textbf{Setup and Protocol.}
\input{tables/real_robot}
Real-world experiments use a bimanual AgileX PiPER platform with two 6-DoF PiPER arms, each equipped with a two-finger gripper, as shown in Figure~\ref{fig:real_robot}. Visual observations come from three RealSense D435i cameras: one mounted on each wrist for eye-in-hand views and one head camera for a third-person view. We evaluate three tabletop tasks of increasing difficulty: \textit{Place a Cube into a Plate}, \textit{Place a Can on a Round Target}, and \textit{Fold a Towel}. The tasks progress from placing a small rigid object inside a plate, to transporting and releasing a can upright on a target, to folding a deformable object. For each task we collect 100 demonstrations and fine-tune each policy for 20k steps. All inference configurations of a given model, namely standard sequential sampling, TeaCache, ParaSolver and \modelnamenc{}, share the same fine-tuned weights and differ only in the sampling procedure, so differences in task outcome isolate the effect of the sampler.

Each configuration is evaluated over 20 trials per task. At the start of every trial, the manipulated object is placed at a randomized initial position within the reachable workspace. For the two placement tasks, the plate or round target is also placed within the workspace. The policy then runs closed-loop from the current observations until it releases the object and retracts, or until a fixed time limit is reached, in which case the trial is counted as a failure. A trial is judged successful by a human operator only if the task-specific criteria below are satisfied at the end of the trial; partial completion is counted as a failure. We report the success rate as the proportion of successful trials, together with inference latency per action chunk measured on the same hardware, and speedup relative to each model's sequential inference on the same task.

\noindent\textbf{Place a Cube into a Plate.}
The robot must grasp a small cube from its randomized initial position, lift it clear of the table, transport it to a plate and release it. The trial is counted as a success only when the cube rests entirely within the rim of the plate after the gripper opens and retracts, and remains there without rolling out. Failures include missing or dropping the cube, placing it on the rim or outside the plate, and displacing the plate during placement. This task requires a stable grasp on a small rigid object followed by an accurate placement, and serves as the baseline test of whether an accelerated sampler preserves basic pick-and-place precision.

\noindent\textbf{Place a Can on a Round Target.}
The robot must grasp an upright can, lift it, move it to the round target, and set it down. A trial is successful only if the can remains upright after the gripper releases it and retracts, with the can's base entirely within the target boundary. Dropping the can during transport, tipping it over, or placing it with any part of its base outside the target boundary counts as a failure. This task tests whether the policy can transport the can and place it upright at the specified location.

\noindent\textbf{Fold a Towel.}
A towel is laid flat on the table with a randomized position and orientation, and the robot must fold it once in half by grasping it along one edge and bringing that edge over to the opposite edge. The trial is counted as a success only when, after the gripper releases, the towel lies folded with the two halves overlapping, the moved edge approximately aligned with the opposite edge, and no corner left unfolded or hanging off the folded shape. Failures include missing the grasp, dragging or crumpling the towel instead of folding it, an incomplete fold that leaves a large portion of the towel exposed, and a fold that opens again after release. This is the most demanding of the three tasks: it involves a deformable object whose configuration changes throughout the motion, so the policy must react to the evolving visual state across the entire trajectory, and it is the task on which any degradation in closed-loop responsiveness or in the coherence of successive action chunks is most likely to appear.\looseness-1

\input{tables/residual_ablation}
\section{Additional Ablation Studies}
\label{sec:add_exp}
\textbf{How do video changes and error propagation affect residual verification?}
We investigate whether residual verification benefits from accounting for video-state changes and error propagation through subsequent denoising steps. Checking action changes alone may miss the influence of evolving video states, while local residual estimates may not capture their eventual impact on the final action chunk. For \textit{w/o video change}, we set $\gamma_i^v=0$ in \myeqref{eq:terminal_action_contribution} while retaining the original action weight $\gamma_i^a$. For \textit{w/o error propagation}, we replace the scoring weights with $[\gamma_i^v,\gamma_i^a]=[0,1]K_i$, retaining the local action-residual estimate but omitting subsequent propagation. \textit{Full verification (ours)} uses the complete terminal-action contribution score. All variants share the same AVE initialization, sampling schedule, window width, Picard updates, and cumulative budget rule. We compare task success rate and inference latency to assess each factor's contribution to the performance--latency trade-off. As illustrated in Table~\ref{tab:residual}, removing the video-change term reduces latency by only 3.9\% but lowers SR by 6.8 percentage points relative to full verification. Omitting error propagation reduces latency by 28.1\% but incurs a larger SR drop of 13.2 percentage points. These results support retaining both components to maintain task performance, with full verification still achieving a $1.93\times$ speedup over sequential inference.

\par\noindent\textbf{Sensitivity calibration.}
For the ablation in Table~\ref{tab:residual}, we calibrate the 10-step sampler offline
using two fixed observations from randomized RoboTwin expert
demonstrations. At each sequential state, we perturb each modality
separately. We use the displacement to the anchor extrapolation and
a Gaussian perturbation of norm $0.05$. If the displacement norm is
below $10^{-10}$, we replace it with a second such perturbation.
We set $\widehat L_i^{mn}$ to twice the largest observed ratio of
the velocity change in modality $m$ to the input change in modality
$n$, using the norms in Eq.~\eqref{eq:dash-norms} with $\sigma_d=1$.
\par
\vspace{0.2cm}

\input{tables/budget_ablation}
\noindent\textbf{Effect of Cumulative Budgeting on Window Advancement.}
Our cumulative budgeting rule allows later denoising positions to use allowances left unused by earlier positions. This ablation tests whether such sharing reduces inference latency while maintaining task success. We compare \textit{per-position budgeting}, which requires $\eta_i \leq \varepsilon_A/T$ at every accepted position, with \textit{cumulative budgeting (ours)}, which requires $C_b+\sum_{\ell=b+1}^{i}\eta_\ell \leq \varepsilon_A i/T$ at every accepted position $i$. Here, $b$ is the current anchor index, and $C_b$ records the cumulative contribution of previously accepted positions. Both rules accept a contiguous prefix, stopping before the first violation. We keep the full contribution score, total budget $\varepsilon_A$, AVE initialization, window width, and Picard updates fixed, and report SR, inference latency, and speedup. Table~\ref{tab:budget} shows that cumulative budgeting reduces latency by 17.8\% and improves SR by 5.6 percentage points over per-position budgeting, achieving a $1.93\times$ speedup over sequential inference. These results support sharing unused allowances across positions to improve the performance--latency trade-off under the same total contribution budget.\looseness-1

\section{Computational Overhead and Efficiency}
\label{sec:app_compute_efficiency}

\noindent\textbf{Model-evaluation overhead.} We quantify model-evaluation overhead using the ratio of mean total
model-state evaluations (NFE) per action chunk between
\modelnamenc{} and sequential sampling.
We evaluate 10-step configurations across 50
RoboTwin 2.0~\citep{chen2025robotwin} tasks, matching
observations, initial noise, and schedules between methods
for each configuration.
Each evaluated denoising state is counted separately, including
evaluations within parallel batches, repeated refinement evaluations,
and additional anchor evaluations; reused predictions incur no
additional NFE.
State updates, contribution scoring, and communication are excluded.
At $p=G=3$, \modelnamenc{} averages 11.8 evaluations per chunk,
compared with 10 for sequential sampling, an increase of $18\%$.
At $p=G=5$ with the default contribution budget, the reported
3.63 NFE per GPU corresponds to approximately 18.15 evaluations
per chunk across the five GPUs, an increase of about $82\%$
over sequential sampling.
\vspace{0.2cm}

\noindent\textbf{Multi-GPU speedup.}
For Motus~\citep{bi2026motus}, we compare single- and multi-GPU
execution with the same sampling configuration and
model-evaluation workload for each window size.
Let $L_{\mathrm{DASH}}(p,G)$ denote the mean inference latency
per action chunk with window size $p$ and $G$ GPUs.
We define the execution gain as
$H(p,G)=L_{\mathrm{DASH}}(p,1)/L_{\mathrm{DASH}}(p,G)$.
At $p=3$, latency decreases from $2592.50$ to
$1146\,\mathrm{ms}$ on one and three NVIDIA L40S GPUs,
respectively, yielding $H(3,3)=2.26$.
At $p=5$, execution on one and five GPUs takes $2706$ and
$949\,\mathrm{ms}$, respectively, yielding $H(5,5)=2.85$.
We define net speedup over sequential sampling as
$S(p,G)=L_{\mathrm{baseline}}/L_{\mathrm{DASH}}(p,G)$,
where $L_{\mathrm{baseline}}$ is the latency of the single-GPU,
10-evaluation sequential sampler measured on paired inputs.
With $L_{\mathrm{baseline}}=1833\,\mathrm{ms}$,
this gives $S(3,3)=1.60$ and $S(5,5)=1.93$.
The three-GPU configuration therefore achieves a $1.60\times$
speedup with an $18\%$ increase in model-state evaluations,
while the five-GPU configuration provides a larger latency reduction.
Thus, $H$ measures multi-GPU acceleration of the same
\modelnamenc{} workload, while $S$ measures its net latency
improvement over sequential sampling, including additional
evaluations and execution overhead.

\section{Limitations} 
\modelnamenc{} trades additional model evaluations for reduced
sequential execution depth, with latency gains depending on
the available parallel computing resources and communication
overhead. Hardware-aware window scheduling and more efficient
inter-GPU communication could further improve this
computation--latency trade-off across hardware configurations.
Our acceptance criterion relies on sensitivity estimates
calibrated from a finite set of state pairs, and the
contribution budget bounds actual action deviation under valid
sensitivity upper bounds. Future work could improve the
robustness of these estimates through more representative
calibration pairs and conservative sensitivity estimation,
particularly when extending DASH to new models, sampling
schedules, or input distributions.

\begingroup
\lefthyphenmin=2\relax
\righthyphenmin=3\relax
\emergencystretch=1em\relax
\makeatletter
\@ifpackageloaded{amsthm}{%
\newtheoremstyle{dashresult}
  {6pt plus 2pt minus 1pt}{6pt plus 2pt minus 1pt}
  {\itshape}{}{\bfseries}{}{0.5em}
  {\thmname{#1}\thmnumber{ #2}\thmnote{ (#3)}}
\theoremstyle{dashresult}
}{}
\makeatother
\newtheorem{dashlemma}{Lemma}
\newtheorem{dashtheorem}[dashlemma]{Theorem}
\newtheorem{dashassumption}{Assumption}
\ifcsname proof\endcsname\else
\newenvironment{proof}{\par\noindent\textit{Proof.}\ \ignorespaces}{\hfill$\square$\par\medskip}
\fi

\section{Theoretical Analysis}
\label{app:dash-theory}

A change in the video latent can affect actions several steps later.
We trace this influence backward to derive the weights in Eq.~\eqref{eq:terminal_action_weights}.
For any nonnegative weights, DASH advances and respects its score
budget (Lemma~\ref{lem:dash-progress}). Under the sensitivity bounds
below, this budget controls action deviation at \emph{every accepted
denoising position} (Theorem~\ref{thm:dash-action}).

\subsection{Setup and Notation}
\label{sec:dash-setup}

We assume exact arithmetic and compare DASH with sequential Euler
sampling using identical initial noise, conditioning $c$, and sampling
schedule. At denoising position $i$, the joint state
$\mathbf{X}_i=(\mathbf{V}_i,\mathbf{A}_i)$ contains a future-video
latent and the full action chunk at noise levels $\boldsymbol{\tau}_i$.
Following Section~3.1, the sequential reference starts at
$\mathbf{X}_0^*=\mathbf{X}_0$ and satisfies
\begin{equation}
  \label{eq:dash-sequential}
  \begin{aligned}
    \mathbf{X}_i^* &= G_i(\mathbf{X}_{i-1}^*,c),\\
    [G_i(\mathbf{X},c)]^m
      &= \mathbf{X}^m+\Delta\tau_{i-1}^m f_{i-1}^m(\mathbf{X}).
  \end{aligned}
\end{equation}
Here $m\in\{v,a\}$ indexes the modality. We write
\[
  f_i(\mathbf{X})=f_\theta(\mathbf{X},\boldsymbol{\tau}_i,c),
  \qquad
  \Delta\tau_{i-1}^m=\tau_i^m-\tau_{i-1}^m.
\]

For a video latent with $D_v$ scalar elements and an action chunk
$\mathbf{A}\in\mathbb{R}^{H_a\times D_a}$, we use
\begin{equation}
  \label{eq:dash-norms}
  \begin{aligned}
    \lVert\mathbf{V}\rVert_v
      &= \sqrt{\frac{1}{D_v}\sum_{e=1}^{D_v}V_e^2},\\
    \lVert\mathbf{A}\rVert_a
      &= \max_{t,d}\frac{|A_{t,d}|}{\sigma_d}.
  \end{aligned}
\end{equation}
The maximum spans all time indices and action dimensions.
Calibration and sampling share the same scales $\sigma_d>0$.
For any joint quantity $\mathbf{Y}=(\mathbf{Y}^v,\mathbf{Y}^a)$,
we collect these magnitudes in a column vector
\begin{equation}
  \label{eq:dash-magnitudes}
  \overline{\mathbf{Y}} =
  \bigl(\lVert\mathbf{Y}^v\rVert_v,
        \lVert\mathbf{Y}^a\rVert_a\bigr)^\top
  \in\mathbb{R}_{\geq 0}^2.
\end{equation}
All vector inequalities hold componentwise.

\section{Progress and Termination}
\label{app:dash-progress}

Consider a refinement round with fixed anchor $b<T$ and window width
$w=\min(p,T-b)$. We first identify the source of the local Euler
residual in Eq.~\eqref{eq:local_equation_residual}.

\begin{dashlemma}[Residual identity]
  \label{lem:dash-residual}
  For $i=b+1,\ldots,b+w$ and $m\in\{v,a\}$,
  \begin{equation}
    \label{eq:dash-residual}
    \mathbf{d}_i^{m,(k+1)}
    =\Delta\tau_{i-1}^m
      \bigl[f_{i-1}^m(\mathbf{X}_{i-1}^{(k)})
           -f_{i-1}^m(\mathbf{X}_{i-1}^{(k+1)})\bigr].
  \end{equation}
  In particular, $\mathbf{d}_{b+1}^{(k+1)}=\mathbf{0}$.
\end{dashlemma}

\begin{proof}
  Subtracting adjacent Picard updates in Eq.~\eqref{eq:parallel_picard_update} gives
  \begin{equation}
    \label{eq:dash-adjacent}
    \mathbf{X}_i^{m,(k+1)}
      =\mathbf{X}_{i-1}^{m,(k+1)}
       +\Delta\tau_{i-1}^m f_{i-1}^m(\mathbf{X}_{i-1}^{(k)}).
  \end{equation}
  For $i=b+1$, we use $\mathbf{X}_b^{(k+1)}=\mathbf{X}_b^{(k)}$.
  Subtracting $[G_i(\mathbf{X}_{i-1}^{(k+1)},c)]^m$ yields
  Eq.~\eqref{eq:dash-residual}. Both velocity arguments coincide
  at the anchor, so the first residual vanishes.
\end{proof}

The residual thus depends on how much the predicted velocity changes
when we replace the pre-update predecessor with its refined value.

Let $k_i+1$ denote the round in which DASH accepts $i$.
We count each score only upon acceptance, setting
\[
  \eta_i=\eta_i^{(k_i+1)},\qquad
  C_0=0,\qquad
  C_b=\sum_{i=1}^{b}\eta_i
\]
for every accepted prefix, including those ending within a single
window advance.

\begin{dashlemma}[Progress and termination]
  \label{lem:dash-progress}
  Let $T,p\geq 1$ be integers and $\varepsilon_A\geq 0$.
  For any nonnegative weights in Eq.~\eqref{eq:terminal_action_contribution}, DASH accepts at least
  one position per round and terminates within $T$ rounds.
  Every accepted prefix satisfies $C_b\leq\varepsilon_A b/T$.
\end{dashlemma}

\begin{proof}
  Suppose $C_b\leq\varepsilon_A b/T$. The fixed anchor gives
  $\eta_{b+1}^{(k+1)}=0$ by Eq.~\eqref{eq:terminal_action_contribution}. Hence
  \[
    C_b+\eta_{b+1}^{(k+1)}
      =C_b\leq\varepsilon_A\frac{b}{T}
      \leq\varepsilon_A\frac{b+1}{T}.
  \]
  The first candidate passes. The rule in Eq.~\eqref{eq:adaptive_stride} checks every
  subsequent prefix and stops before the first violation.
  Induction from $C_0=0$ proves the budget bound. Since each round
  advances the anchor by at least one position, at most $T$ rounds
  are needed.
\end{proof}

\section{Bounding Action Deviation}
\label{app:dash-action}

\subsection{Modality-Wise Error Propagation}
\label{sec:dash-propagation}

Let $\mathbf{X}_i$ be the accepted state and
$\mathbf{e}_i=\mathbf{X}_i-\mathbf{X}_i^*$ its deviation from the
sequential reference. Since DASH accepts contiguous prefixes, the
updated predecessor is final when $i$ is accepted. It is either the
fixed anchor or a state accepted in the same round. With
$\mathbf{d}_i=\mathbf{d}_i^{(k_i+1)}$, we have
\begin{equation}
  \label{eq:dash-accepted}
  \begin{aligned}
    \boldsymbol{\delta}_{i-1}
      &=\mathbf{X}_{i-1}^{(k_i+1)}-\mathbf{X}_{i-1}^{(k_i)},\\
    \mathbf{X}_i&=G_i(\mathbf{X}_{i-1},c)+\mathbf{d}_i,\\
    \eta_i&=[\gamma_i^v,\gamma_i^a]\,
      \overline{\boldsymbol{\delta}}_{i-1}.
  \end{aligned}
\end{equation}

\begin{dashassumption}[Modality-wise sensitivity bounds]
  \label{ass:dash-sensitivity}
  For each step $i$, the entrywise nonnegative matrix
  $\widehat{\mathbf{L}}_i=(\widehat L_i^{mn})_{m,n\in\{v,a\}}$
  in Eq.~\eqref{eq:step_scaled_sensitivity} satisfies
  \begin{equation}
    \label{eq:dash-sensitivity}
    \overline{f_{i-1}(\mathbf{X})-f_{i-1}(\mathbf{X}')}
      \leq\widehat{\mathbf{L}}_i\,
           \overline{\mathbf{X}-\mathbf{X}'}
  \end{equation}
  for the two pairs $(\mathbf{X}_{i-1}^{(k_i)},\mathbf{X}_{i-1})$
  and $(\mathbf{X}_{i-1},\mathbf{X}_{i-1}^*)$.
\end{dashassumption}

The first pair controls the local residual and the second controls
how earlier errors propagate. Rows index velocity outputs and columns
index state inputs. For example, $\widehat L_i^{av}$ measures the
sensitivity of action velocity to video changes. We use the
step-scaled matrix $\mathbf{K}_i$ from Eq.~\eqref{eq:step_scaled_sensitivity}.

\begin{dashlemma}[Local residual bound]
  \label{lem:dash-local}
  Under Assumption~\ref{ass:dash-sensitivity}, every accepted
  position satisfies
  \begin{equation}
    \label{eq:dash-local}
    \overline{\mathbf{d}}_i
      \leq\mathbf{K}_i\overline{\boldsymbol{\delta}}_{i-1}.
  \end{equation}
\end{dashlemma}

\begin{proof}
  Applying the first comparison in Assumption~\ref{ass:dash-sensitivity}
  to Lemma~\ref{lem:dash-residual} at acceptance gives
  \[
    \begin{aligned}
      \lVert\mathbf{d}_i^m\rVert_m
        &\leq |\Delta\tau_{i-1}^m|
          \sum_{n\in\{v,a\}}\widehat L_i^{mn}
          \lVert\boldsymbol{\delta}_{i-1}^n\rVert_n\\
        &=[\mathbf{K}_i\overline{\boldsymbol{\delta}}_{i-1}]_m.
    \end{aligned}
  \]
  Combining the two modality bounds proves the claim.
\end{proof}

\begin{dashlemma}[One-step error propagation]
  \label{lem:dash-step}
  Under Assumption~\ref{ass:dash-sensitivity},
  $\overline{\mathbf{e}}_0=\mathbf{0}$ and
  \begin{equation}
    \label{eq:dash-step}
    \overline{\mathbf{e}}_i
      \leq (\mathbf{I}_2+\mathbf{K}_i)\overline{\mathbf{e}}_{i-1}
           +\mathbf{K}_i\overline{\boldsymbol{\delta}}_{i-1}.
  \end{equation}
\end{dashlemma}

\begin{proof}
  The initial states coincide. Subtracting the sequential Euler
  recurrence from Eq.~\eqref{eq:dash-accepted} gives
  \begin{equation}
    \label{eq:dash-error-identity}
    \begin{aligned}
      \mathbf{e}_i^m
        ={}&\mathbf{e}_{i-1}^m+\mathbf{d}_i^m\\
           &+\Delta\tau_{i-1}^m
             \bigl[f_{i-1}^m(\mathbf{X}_{i-1})
                  -f_{i-1}^m(\mathbf{X}_{i-1}^*)\bigr].
    \end{aligned}
  \end{equation}
  The triangle inequality and the second comparison in
  Assumption~\ref{ass:dash-sensitivity} yield
  \[
    \overline{\mathbf{e}}_i\leq
    (\mathbf{I}_2+\mathbf{K}_i)\overline{\mathbf{e}}_{i-1}
    +\overline{\mathbf{d}}_i.
  \]
  Substituting Lemma~\ref{lem:dash-local} completes the proof.
\end{proof}

\subsection{From Local Residuals to Action Deviation}
\label{sec:dash-weights}

To trace the effect of each residual on the final action chunk,
we start with the terminal action selector and work backward through
the propagation factors in Eq.~\eqref{eq:dash-step}.
\begin{equation}
  \label{eq:dash-backward}
  \begin{aligned}
    \mathbf{r}_T&=[0,1],\\
    \mathbf{r}_{i-1}&=\mathbf{r}_i(\mathbf{I}_2+\mathbf{K}_i),
       \qquad i=T,\ldots,1.
  \end{aligned}
\end{equation}
The row vector $\mathbf{r}_i$ describes how deviations in either
modality at position $i$ can influence the terminal action.
Expanding the recursion gives the ordered product
\begin{equation}
  \label{eq:dash-product}
  \mathbf{r}_i=[0,1](\mathbf{I}_2+\mathbf{K}_T)
    \cdots(\mathbf{I}_2+\mathbf{K}_{i+1}),
\end{equation}
where the empty product at $i=T$ equals $\mathbf{I}_2$.
Applying $\mathbf{r}_i$ to the local residual bound in
Lemma~\ref{lem:dash-local} recovers the contribution weights and
score in Eqs.~\eqref{eq:terminal_action_weights} and~\eqref{eq:terminal_action_contribution},
\begin{equation}
  \label{eq:dash-weights}
  \begin{aligned}
    \relax[\gamma_i^v,\gamma_i^a]&=\mathbf{r}_i\mathbf{K}_i,\\
    \eta_i&=\mathbf{r}_i\mathbf{K}_i
      \overline{\boldsymbol{\delta}}_{i-1}.
  \end{aligned}
\end{equation}

\noindent\textbf{Role of video--action coupling.}
Writing $\mathbf{r}_i=[r_i^v,r_i^a]$, we can separate the two
contributions to the video weight,
\begin{equation}
  \label{eq:dash-coupling}
  \gamma_i^v=
    \underbrace{r_i^v K_i^{vv}}_{\text{indirect}}
    +\underbrace{r_i^a K_i^{av}}_{\text{direct}}.
\end{equation}
The direct term captures the immediate effect of a video change on
action velocity. Even if $K_i^{av}=0$, a video residual can still
affect actions at later steps through $r_i^v$. The indirect term
accounts for this effect.

For example, suppose $T\geq 2$ and $K_{T-1}^{av}=0$. Then
\[
  \mathbf{r}_{T-1}=[K_T^{av},\,1+K_T^{aa}].
\]
Substituting this row into Eq.~\eqref{eq:dash-coupling} gives
\[
  \gamma_{T-1}^v=K_T^{av}K_{T-1}^{vv}.
\]
The video change at the input to step $T-1$ thus receives positive
weight whenever both factors are positive.

\subsection{Action Deviation Along the Trajectory}
\label{sec:dash-trajectory}

To bound the video and action errors at each accepted position,
define $\mathbf{z}_i=(z_i^v,z_i^a)^\top$ by
$\mathbf{z}_0=\mathbf{0}$ and
\[
  \mathbf{z}_i=(\mathbf{I}_2+\mathbf{K}_i)\mathbf{z}_{i-1}
    +\mathbf{K}_i\overline{\boldsymbol{\delta}}_{i-1}.
\]

\begin{dashtheorem}[Conditional action-deviation bound]
  \label{thm:dash-action}
  Consider DASH with Eqs.~\eqref{eq:terminal_action_weights} and~\eqref{eq:adaptive_stride} in exact arithmetic.
  Under Assumption~\ref{ass:dash-sensitivity}, at each accepted
  denoising position $b\in\{1,\ldots,T\}$, we have $r_b^a\geq 1$ and
  \begin{equation}
    \label{eq:dash-prefix-bound}
    \boxed{
      \lVert\mathbf{A}_b-\mathbf{A}_b^*\rVert_a
      \leq z_b^a
      \leq \frac{C_b}{r_b^a}
      \leq \frac{b\,\varepsilon_A}{T\,r_b^a}.
    }
  \end{equation}
  The two action chunks are compared at noise level $\tau_b^a$.
  At the final position,
  \begin{equation}
    \label{eq:dash-terminal-bound}
    \boxed{
      \lVert\mathbf{A}_T-\mathbf{A}_T^*\rVert_a
      \leq z_T^a=C_T\leq\varepsilon_A.
    }
  \end{equation}
\end{dashtheorem}

\begin{proof}
  The matrices $\mathbf{K}_i$ are entrywise nonnegative.
  Starting from $\overline{\mathbf{e}}_0=\mathbf{z}_0=\mathbf{0}$,
  Lemma~\ref{lem:dash-step} therefore gives
  $\overline{\mathbf{e}}_i\leq\mathbf{z}_i$ by induction.
  In the reverse direction, Eq.~\eqref{eq:dash-backward} gives
  $\mathbf{r}_{i-1}=\mathbf{r}_i+\mathbf{r}_i\mathbf{K}_i
  \geq\mathbf{r}_i$ starting from $\mathbf{r}_T=[0,1]$.
  Thus $r_b^a\geq 1$ and $r_b^v\geq 0$.
  By Eq.~\eqref{eq:dash-weights},
  \begin{equation}
    \label{eq:dash-score-recursion}
    \begin{aligned}
      \mathbf{r}_i\mathbf{z}_i
        &=\mathbf{r}_i(\mathbf{I}_2+\mathbf{K}_i)\mathbf{z}_{i-1}
          +\mathbf{r}_i\mathbf{K}_i\overline{\boldsymbol{\delta}}_{i-1}\\
        &=\mathbf{r}_{i-1}\mathbf{z}_{i-1}+\eta_i.
    \end{aligned}
  \end{equation}
  Summing from $i=1$ to $b$ and using $\mathbf{z}_0=\mathbf{0}$ yields
  \begin{equation}
    \label{eq:dash-score-identity}
    \mathbf{r}_b\overline{\mathbf{e}}_b
      \leq\mathbf{r}_b\mathbf{z}_b
      =\sum_{i=1}^{b}\eta_i=C_b.
  \end{equation}
  Expanding $\mathbf{r}_b\mathbf{z}_b$ and using $z_b^v\geq 0$ gives
  \[
    \lVert\mathbf{A}_b-\mathbf{A}_b^*\rVert_a
      \leq z_b^a
      =\frac{C_b-r_b^v z_b^v}{r_b^a}
      \leq\frac{C_b}{r_b^a}.
  \]
  Lemma~\ref{lem:dash-progress} gives $C_b\leq b\varepsilon_A/T$,
  proving Eq.~\eqref{eq:dash-prefix-bound}. At $b=T$,
  $\mathbf{r}_T=[0,1]$ yields $z_T^a=C_T$, proving
  Eq.~\eqref{eq:dash-terminal-bound}.
\end{proof}

The score $C_b$ accounts for both action and video errors. Dividing
by $r_b^a$ tightens the bound on the current action error whenever
$C_b>0$ and $r_b^a>1$. We can also remove the contribution of video
errors that may affect later action predictions.
By Eq.~\eqref{eq:dash-score-identity}, this reduces the bound by
\[
  \frac{C_b}{r_b^a}-z_b^a=\frac{r_b^v z_b^v}{r_b^a}.
\]
At the final step, $r_T^v=0$ and the two bounds coincide.
Updating $\mathbf{z}_b$ requires only two scalars and no additional
model evaluations.

\par
\endgroup

\section{Qualitative Results and Visualization}
\label{sec:qualitative_appendix}

We provide predicted video frames and action trajectories for Motus~\citep{bi2026motus} on RoboTwin 2.0~\citep{chen2025robotwin}, following the comparison settings, frame alignment, and action-dimension selection described in Section~\ref{sec:qualitative_main}.
The four tasks are \texttt{handover block} (Figure~\ref{fig:qualitative_1}), \texttt{move pillbottle pad} (Figure~\ref{fig:qualitative_2}), \texttt{lift pot} (Figure~\ref{fig:qualitative_3}), and \mbox{\texttt{move stapler pad} (Figure~\ref{fig:qualitative_4})}.
\input{tables/qual_analysis/1_qual}
\input{tables/qual_analysis/2_qual}
\input{tables/qual_analysis/3_qual}
\input{tables/qual_analysis/4_qual}

%% file: tables/real_robot.tex
\begin{figure}[t]
    \centering
    \includegraphics[width=\linewidth]{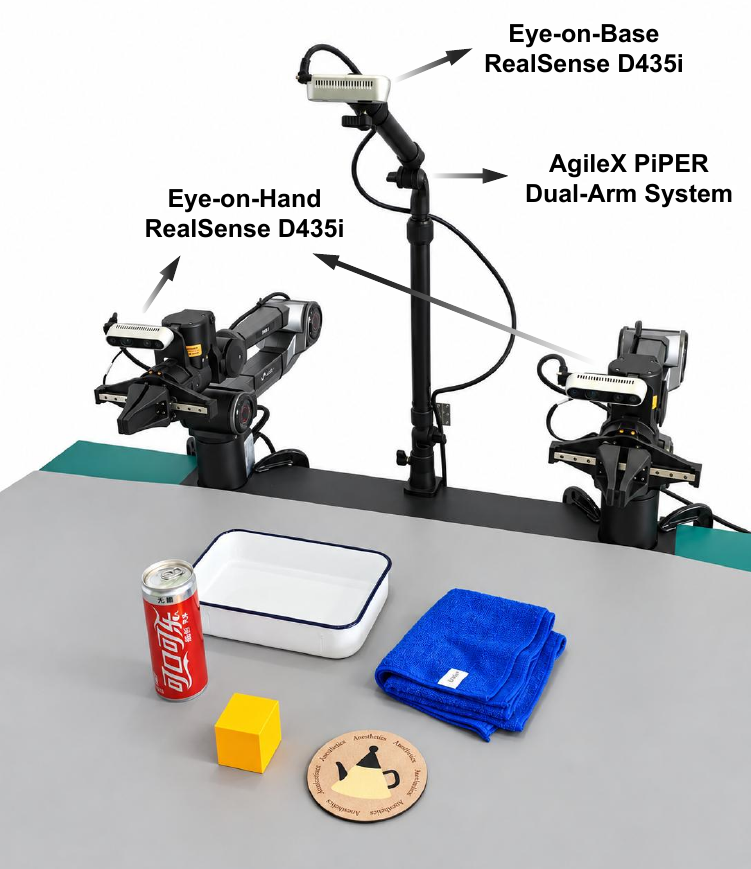}
    \captionsetup{font=small,skip=4pt}
    \caption{Real-world experimental setup.}
    \label{fig:real_robot}
\end{figure}

%% file: tables/residual_ablation.tex
\begin{table}[t]
    \centering
    \small
    \setlength{\tabcolsep}{3pt}
    \renewcommand{\arraystretch}{0.95}
    \captionsetup{font=small,position=top,skip=4pt}

    \caption{\textbf{Ablation of residual verification components}
    on RoboTwin 2.0~\citep{chen2025robotwin}.
    \colorbox{linecolor1}{\textbf{Best}} and \colorbox{secondbestcolor}{second best} are highlighted.}
    \label{tab:residual}

    \begin{tabularx}{\linewidth}{@{}>{\raggedright\arraybackslash}Xccc@{}}
        \toprule[0.95pt]
        Method
        & SR $\uparrow$
        & Latency $\downarrow$
        & Speedup $\uparrow$ \\
        \midrule[0.6pt]
        Motus~\citep{bi2026motus}
        & \secondbestresult{86.8\%} & 1833\,ms & $1.00\times$ \\
        \quad w/o video change
        & 81.5\% & \secondbestresult{912\,ms} & \secondbestresult{$2.01\times$} \\
        \quad w/o error propagation
        & 75.1\% & \bestresult{682\,ms} & \bestresult{$2.69\times$} \\
        \quad \textbf{Full verification (ours)}
        & \bestresult{88.3\%} & 949\,ms & $1.93\times$ \\
        \bottomrule[0.95pt]
    \end{tabularx}
\end{table}

%% file: tables/budget_ablation.tex
\begin{table}[t]
    \centering
    \small
    \setlength{\tabcolsep}{3pt}
    \renewcommand{\arraystretch}{0.95}
    \captionsetup{font=small,position=top,skip=4pt}

    \caption{\textbf{Ablation of budgeting strategies}
    on RoboTwin 2.0~\citep{chen2025robotwin}.
    \colorbox{linecolor1}{\textbf{Best}} and \colorbox{secondbestcolor}{second best} are highlighted.}
    \label{tab:budget}

    \begin{tabularx}{\linewidth}{@{}>{\raggedright\arraybackslash}Xccc@{}}
        \toprule[0.95pt]
        Method
        & SR $\uparrow$
        & Latency $\downarrow$
        & Speedup $\uparrow$ \\
        \midrule[0.6pt]
        Motus~\citep{bi2026motus}
        & \secondbestresult{86.8\%} & 1833\,ms & $1.00\times$ \\
        Per-position budget
        & 82.7\% & \secondbestresult{1154\,ms} & \secondbestresult{$1.59\times$} \\
        \textbf{Cumulative budget (ours)}
        & \bestresult{88.3\%} & \bestresult{949\,ms} & \bestresult{$1.93\times$} \\
        \bottomrule[0.95pt]
    \end{tabularx}
\end{table}

%% file: tables/qual_analysis/1_qual.tex
\begin{figure*}[t]
    \centering
    \captionsetup[subfigure]{
        font=large,
        labelfont=bf,
        textfont=bf,
        position=top,
        skip=5pt
    }

    \begin{subfigure}[t]{0.56\textwidth}
        \centering
        \caption{Predicted video frames}
        \includegraphics[width=\linewidth]{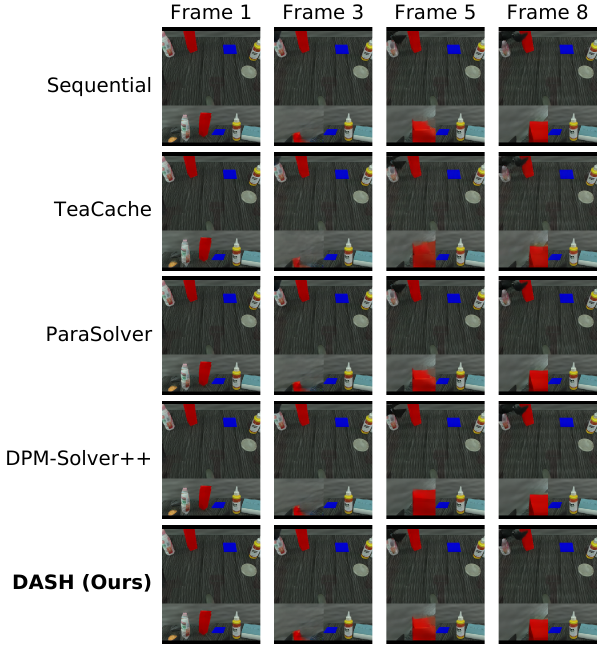}
        \label{fig:qualitative_1_video}
    \end{subfigure}%
    \hfill
    \begin{subfigure}[t]{0.38\textwidth}
        \centering
        \caption{Action trajectories}
        \includegraphics[width=\linewidth]{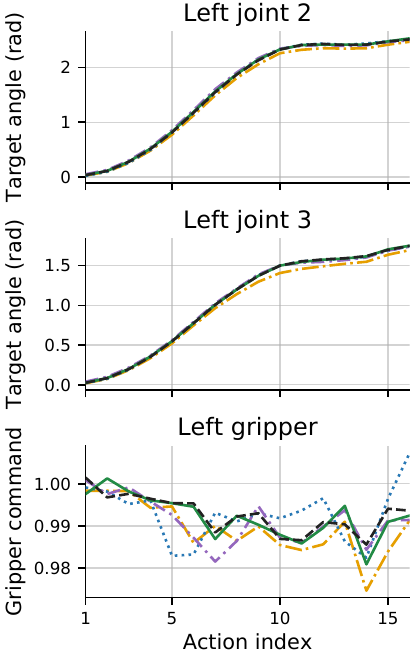}
        \label{fig:qualitative_1_action}
    \end{subfigure}

    \par\vspace{3pt}
    \includegraphics[width=0.95\textwidth]{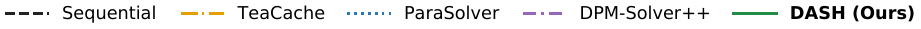}

    \captionsetup{font=normalsize}
    \caption{\textbf{Qualitative results} on the \texttt{"handover block"} task.
    (a) Predicted video frames at timesteps 1, 3, 5, and 8.
    (b) Predicted joint angles and gripper commands over a 16-step
    action chunk, with Sequential as the reference.}
    \label{fig:qualitative_1}
\end{figure*}

%% file: tables/qual_analysis/2_qual.tex
\begin{figure*}[t]
    \centering
    \captionsetup[subfigure]{
        font=large,
        labelfont=bf,
        textfont=bf,
        position=top,
        skip=5pt
    }

    \begin{subfigure}[t]{0.56\textwidth}
        \centering
        \caption{Predicted video frames}
        \includegraphics[width=\linewidth]{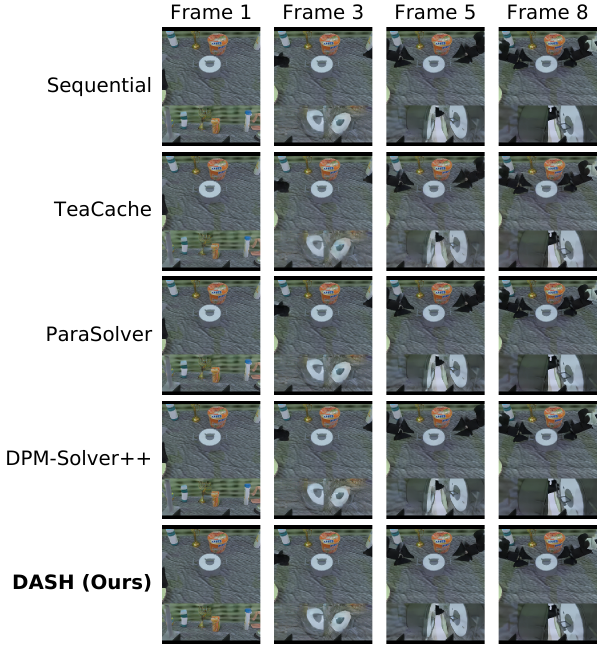}
        \label{fig:qualitative_2_video}
    \end{subfigure}%
    \hfill
    \begin{subfigure}[t]{0.38\textwidth}
        \centering
        \caption{Action trajectories}
        \includegraphics[width=\linewidth]{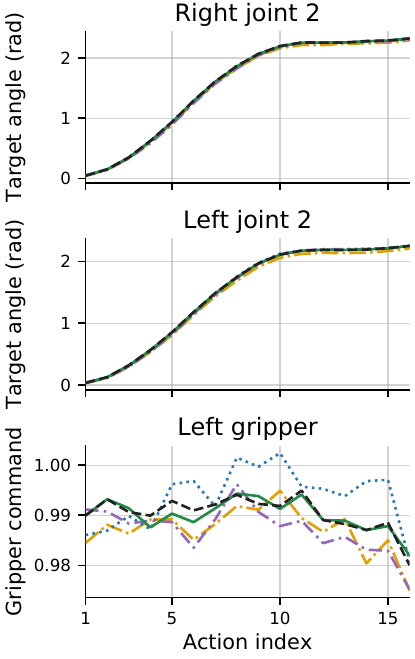}
        \label{fig:qualitative_2_action}
    \end{subfigure}

    \par\vspace{3pt}
    \includegraphics[width=0.95\textwidth]{figs/qualitative/qualitative_legend.pdf}

    \captionsetup{font=normalsize}
    \caption{\textbf{Qualitative results} on the \texttt{"move pillbottle pad"}.
    (a) Predicted video frames at timesteps 1, 3, 5, and 8.
    (b) Predicted joint angles and gripper commands over a 16-step
    action chunk, with Sequential as the reference.}
    \label{fig:qualitative_2}
\end{figure*}

%% file: tables/qual_analysis/3_qual.tex
\begin{figure*}[t]
    \centering
    \captionsetup[subfigure]{
        font=large,
        labelfont=bf,
        textfont=bf,
        position=top,
        skip=5pt
    }

    \begin{subfigure}[t]{0.56\textwidth}
        \centering
        \caption{Predicted video frames}
        \includegraphics[width=\linewidth]{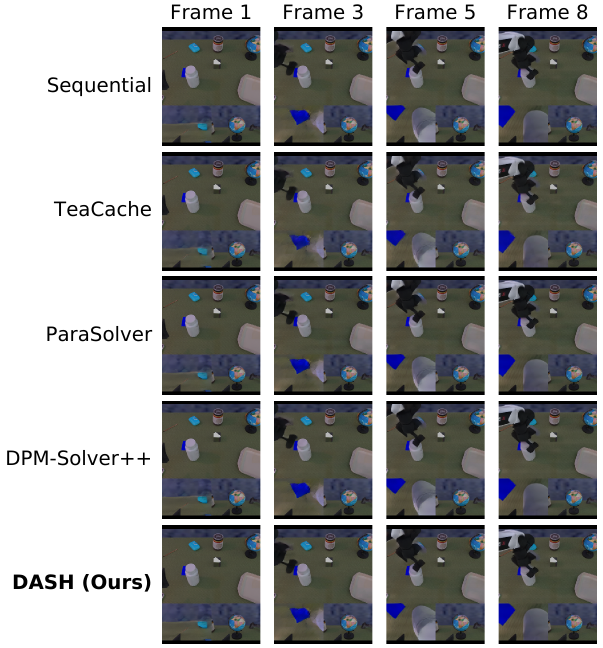}
        \label{fig:qualitative_3_video}
    \end{subfigure}%
    \hfill
    \begin{subfigure}[t]{0.38\textwidth}
        \centering
        \caption{Action trajectories}
        \includegraphics[width=\linewidth]{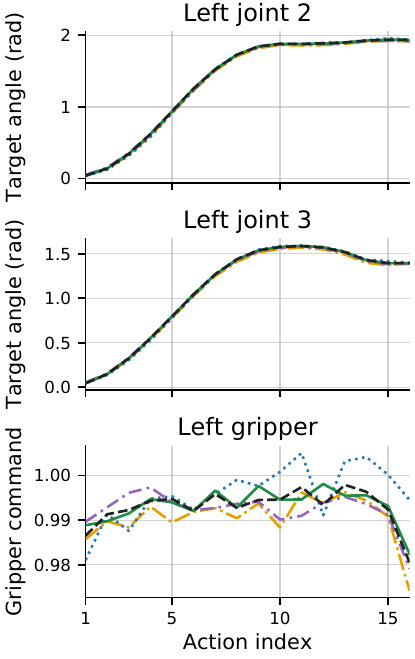}
        \label{fig:qualitative_3_action}
    \end{subfigure}

    \par\vspace{3pt}
    \includegraphics[width=0.95\textwidth]{figs/qualitative/qualitative_legend.pdf}

    \captionsetup{font=normalsize}
    \caption{\textbf{Qualitative results} on the \texttt{"lift pot"}.
    (a) Predicted video frames at timesteps 1, 3, 5, and 8.
    (b) Predicted joint angles and gripper commands over a 16-step
    action chunk, with Sequential as the reference.}
    \label{fig:qualitative_3}
\end{figure*}

%% file: tables/qual_analysis/4_qual.tex
\begin{figure*}[t]
    \centering
    \captionsetup[subfigure]{
        font=large,
        labelfont=bf,
        textfont=bf,
        position=top,
        skip=5pt
    }

    \begin{subfigure}[t]{0.56\textwidth}
        \centering
        \caption{Predicted video frames}
        \includegraphics[width=\linewidth]{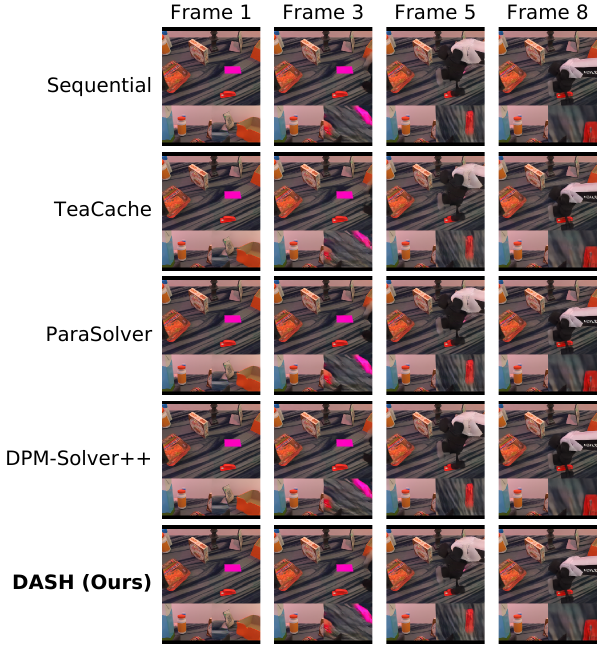}
        \label{fig:qualitative_4_video}
    \end{subfigure}%
    \hfill
    \begin{subfigure}[t]{0.38\textwidth}
        \centering
        \caption{Action trajectories}
        \includegraphics[width=\linewidth]{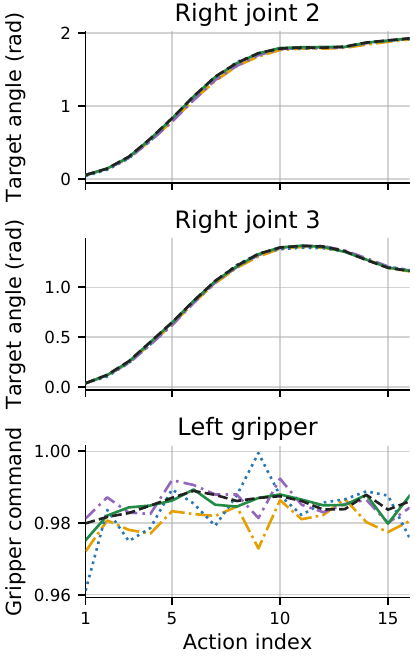}
        \label{fig:qualitative_4_action}
    \end{subfigure}

    \par\vspace{3pt}
    \includegraphics[width=0.95\textwidth]{figs/qualitative/qualitative_legend.pdf}

    \captionsetup{font=normalsize}
    \caption{\textbf{Qualitative results} on the \texttt{"move stapler pad"}.
    (a) Predicted video frames at timesteps 1, 3, 5, and 8.
    (b) Predicted joint angles and gripper commands over a 16-step
    action chunk, with Sequential as the reference.}
    \label{fig:qualitative_4}
\end{figure*}

%% file: main.bib
@String(CVPR= {IEEE Conf. Comput. Vis. Pattern Recog.})

@String(ICCV= {Int. Conf. Comput. Vis.})

@article{du2023learning,
  title={Learning universal policies via text-guided video generation},
  author={Du, Yilun and Yang, Sherry and Dai, Bo and Dai, Hanjun and Nachum, Ofir and Tenenbaum, Josh and Schuurmans, Dale and Abbeel, Pieter},
  journal={Advances in neural information processing systems},
  volume={36},
  pages={9156--9172},
  year={2023}
}

@inproceedings{wu2024unleashing,
  title={Unleashing large-scale video generative pre-training for visual robot manipulation},
  author={Wu, Hongtao and Jing, Ya and Cheang, Chilam and Chen, Guangzeng and Xu, Jiafeng and Li, Xinghang and Liu, Minghuan and Li, Hang and Kong, Tao},
  booktitle={International Conference on Learning Representations},
  volume={2024},
  pages={10641--10662},
  year={2024}
}

@article{zhou2024robodreamer,
  title={Robodreamer: Learning compositional world models for robot imagination},
  author={Zhou, Siyuan and Du, Yilun and Chen, Jiaben and Li, Yandong and Yeung, Dit-Yan and Gan, Chuang},
  journal={arXiv preprint arXiv:2404.12377},
  year={2024}
}

@article{bharadhwaj2024gen2act,
  title={Gen2act: Human video generation in novel scenarios enables generalizable robot manipulation},
  author={Bharadhwaj, Homanga and Dwibedi, Debidatta and Gupta, Abhinav and Tulsiani, Shubham and Doersch, Carl and Xiao, Ted and Shah, Dhruv and Xia, Fei and Sadigh, Dorsa and Kirmani, Sean},
  journal={arXiv preprint arXiv:2409.16283},
  year={2024}
}

@article{won2025dual,
  title={Dual-stream diffusion for world-model augmented vision-language-action model},
  author={Won, John and Lee, Kyungmin and Jang, Huiwon and Kim, Dongyoung and Shin, Jinwoo},
  journal={arXiv preprint arXiv:2510.27607},
  year={2025}
}

@article{cheang2024gr,
  title={Gr-2: A generative video-language-action model with web-scale knowledge for robot manipulation},
  author={Cheang, Chi-Lam and Chen, Guangzeng and Jing, Ya and Kong, Tao and Li, Hang and Li, Yifeng and Liu, Yuxiao and Wu, Hongtao and Xu, Jiafeng and Yang, Yichu and others},
  journal={arXiv preprint arXiv:2410.06158},
  year={2024}
}

@article{kim2026cosmos,
  title={Cosmos policy: Fine-tuning video models for visuomotor control and planning},
  author={Kim, Moo Jin and Gao, Yihuai and Lin, Tsung-Yi and Lin, Yen-Chen and Ge, Yunhao and Lam, Grace and Liang, Percy and Song, Shuran and Liu, Ming-Yu and Finn, Chelsea and others},
  journal={arXiv preprint arXiv:2601.16163},
  year={2026}
}

@article{zhou2025act2goal,
  title={Act2goal: From world model to general goal-conditioned policy},
  author={Zhou, Pengfei and Chen, Liliang and Chen, Shengcong and Chen, Di and Zhao, Wenzhi and Jin, Rongjun and Ren, Guanghui and Luo, Jianlan},
  journal={arXiv preprint arXiv:2512.23541},
  year={2025}
}

@article{ye2026world,
  title={World action models are zero-shot policies},
  author={Ye, Seonghyeon and Ge, Yunhao and Zheng, Kaiyuan and Gao, Shenyuan and Yu, Sihyun and Kurian, George and Indupuru, Suneel and Tan, You Liang and Zhu, Chuning and Xiang, Jiannan and others},
  journal={arXiv preprint arXiv:2602.15922},
  year={2026}
}

@article{zhu2025unified,
  title={Unified world models: Coupling video and action diffusion for pretraining on large robotic datasets},
  author={Zhu, Chuning and Yu, Raymond and Feng, Siyuan and Burchfiel, Benjamin and Shah, Paarth and Gupta, Abhishek},
  journal={arXiv preprint arXiv:2504.02792},
  year={2025}
}

@article{yang2025covar,
  title={CoVAR: Co-generation of Video and Action for Robotic Manipulation via Multi-Modal Diffusion},
  author={Yang, Liudi and Bai, Yang and Eskandar, George and Shen, Fengyi and Altillawi, Mohammad and Chen, Dong and Liu, Ziyuan and Valada, Abhinav},
  journal={arXiv preprint arXiv:2512.16023},
  year={2025}
}

@article{pai2025mimic,
  title={mimic-video: Video-action models for generalizable robot control beyond vlas},
  author={Pai, Jonas and Achenbach, Liam and Montesinos, Victoriano and Forrai, Benedek and Mees, Oier and Nava, Elvis},
  journal={arXiv preprint arXiv:2512.15692},
  year={2025}
}

@article{li2026causal,
  title={Causal world modeling for robot control},
  author={Li, Lin and Zhang, Qihang and Luo, Yiming and Yang, Shuai and Wang, Ruilin and Han, Fei and Yu, Mingrui and Gao, Zelin and Xue, Nan and Zhu, Xing and others},
  journal={arXiv preprint arXiv:2601.21998},
  year={2026}
}

@article{hu2024video,
  title={Video prediction policy: A generalist robot policy with predictive visual representations},
  author={Hu, Yucheng and Guo, Yanjiang and Wang, Pengchao and Chen, Xiaoyu and Wang, Yen-Jen and Zhang, Jianke and Sreenath, Koushil and Lu, Chaochao and Chen, Jianyu},
  journal={arXiv preprint arXiv:2412.14803},
  year={2024}
}

@article{feng2025vidarc,
  title={Vidarc: Embodied video diffusion model for closed-loop control},
  author={Feng, Yao and Xiang, Chendong and Mao, Xinyi and Tan, Hengkai and Zhang, Zuyue and Huang, Shuhe and Zheng, Kaiwen and Liu, Haitian and Su, Hang and Zhu, Jun},
  journal={arXiv preprint arXiv:2512.17661},
  year={2025}
}

@article{liang2025video,
  title={Video generators are robot policies},
  author={Liang, Junbang and Tokmakov, Pavel and Liu, Ruoshi and Sudhakar, Sruthi and Shah, Paarth and Ambrus, Rares and Vondrick, Carl},
  journal={arXiv preprint arXiv:2508.00795},
  year={2025}
}

@inproceedings{bi2026motus,
  title={Motus: A unified latent action world model},
  author={Bi, Hongzhe and Tan, Hengkai and Xie, Shenghao and Wang, Zeyuan and Huang, Shuhe and Liu, Haitian and Zhao, Ruowen and Feng, Yao and Xiang, Chendong and Rong, Yinze and others},
  booktitle={Proceedings of the IEEE/CVF Conference on Computer Vision and Pattern Recognition},
  pages={35101--35113},
  year={2026}
}

@article{chen2025robotwin,
  title={Robotwin 2.0: A scalable data generator and benchmark with strong domain randomization for robust bimanual robotic manipulation},
  author={Chen, Tianxing and Chen, Zanxin and Chen, Baijun and Cai, Zijian and Liu, Yibin and Li, Zixuan and Liang, Qiwei and Lin, Xianliang and Ge, Yiheng and Gu, Zhenyu and others},
  journal={arXiv preprint arXiv:2506.18088},
  year={2025}
}

@article{yuan2026fast,
  title={Fast-wam: Do world action models need test-time future imagination?},
  author={Yuan, Tianyuan and Dong, Zibin and Liu, Yicheng and Zhao, Hang},
  journal={arXiv preprint arXiv:2603.16666},
  year={2026}
}

@article{li2026efficient,
  title={Efficient-WAM: A 1B-Parameter World-Action Model with Low-Cost Future Imagination},
  author={Li, Jiajun and Guo, Tiecheng and Ye, Yifan and Zhang, Rongyu and Chi, Xiaowei and Sun, Qianpu and Li, Ying and Lou, Yunfan and Huang, Yan and Lu, Zhihe and others},
  journal={arXiv preprint arXiv:2606.10040},
  year={2026}
}

@article{zhang2026imagewam,
  title={ImageWAM: Do World Action Models Really Need Video Generation, or Just Image Editing?},
  author={Zhang, Yuyang and Zhang, Wenyao and Qi, Zekun and Zhang, He and Lin, Haitao and Zhang, Jingbo and Mu, Yao and Yang, Xiaokang and Zeng, Wenjun and Jin, Xin},
  journal={arXiv preprint arXiv:2606.19531},
  year={2026}
}

@article{li2026light,
  title={Light-WAM: Efficient World Action Models with State-Fusion Action Decoding},
  author={Li, Ziang and Cheng, Dongzhou and Wang, Yibin and Wang, Shiyue and Xu, Xiaoyang and Weng, Lingxuan and Wang, Juan and Wang, Jiaqi},
  journal={arXiv preprint arXiv:2606.08242},
  year={2026}
}

@article{akbari2026flash,
  title={Flash-WAM: Modality-Aware Distillation for World Action Models},
  author={Akbari, Arman and Zhang, Ci and Akbari, Arash and Zhao, Lin and Chen, Yixiao and Chen, Weiwei and Zhang, Xuan and Yuan, Geng and Wang, Yanzhi},
  journal={arXiv preprint arXiv:2606.05254},
  year={2026}
}

@article{cai2026aha,
  title={AHA-WAM: Asynchronous Horizon-Adaptive World-Action Modeling with Observation-Guided Context Routing},
  author={Cai, Jisong and Ling, Long and Chu, Shiwei and Liu, Zhongshan and Kang, Jiayue and Liang, Zhixuan and Xu, Wenjie and Mao, Yinan and Zhang, Weinan and Yang, Xiaokang and others},
  journal={arXiv preprint arXiv:2606.09811},
  year={2026}
}

@article{guo2026unified,
  title={Unified 4d world action modeling from video priors with asynchronous denoising},
  author={Guo, Jun and Li, Qiwei and Li, Peiyan and Chen, Zilong and Sun, Nan and Su, Yifei and Wang, Heyun and Zhang, Yuan and Li, Xinghang and Liu, Huaping},
  journal={arXiv preprint arXiv:2604.26694},
  year={2026}
}

@inproceedings{liu2025timestep,
  title={Timestep embedding tells: It’s time to cache for video diffusion model},
  author={Liu, Feng and Zhang, Shiwei and Wang, Xiaofeng and Wei, Yujie and Qiu, Haonan and Zhao, Yuzhong and Zhang, Yingya and Ye, Qixiang and Wan, Fang},
  booktitle={2025 IEEE/CVF Conference on Computer Vision and Pattern Recognition (CVPR)},
  pages={7353--7363},
  year={2025},
  organization={IEEE}
}

@inproceedings{tang2024accelerating,
  title={Accelerating parallel sampling of diffusion models},
  author={Tang, Zhiwei and Tang, Jiasheng and Luo, Hao and Wang, Fan and Chang, Tsung-Hui},
  booktitle={Forty-first International Conference on Machine Learning},
  year={2024}
}

@article{shih2023parallel,
  title={Parallel sampling of diffusion models},
  author={Shih, Andy and Belkhale, Suneel and Ermon, Stefano and Sadigh, Dorsa and Anari, Nima},
  journal={Advances in Neural Information Processing Systems},
  volume={36},
  pages={4263--4276},
  year={2023}
}

@article{song2020denoising,
  title={Denoising diffusion implicit models},
  author={Song, Jiaming and Meng, Chenlin and Ermon, Stefano},
  journal={arXiv preprint arXiv:2010.02502},
  year={2020}
}

@article{lu2022dpm,
  title={Dpm-solver: A fast ode solver for diffusion probabilistic model sampling in around 10 steps},
  author={Lu, Cheng and Zhou, Yuhao and Bao, Fan and Chen, Jianfei and Li, Chongxuan and Zhu, Jun},
  journal={Advances in neural information processing systems},
  volume={35},
  pages={5775--5787},
  year={2022}
}

@article{lu2025dpm,
  title={Dpm-solver++: Fast solver for guided sampling of diffusion probabilistic models},
  author={Lu, Cheng and Zhou, Yuhao and Bao, Fan and Chen, Jianfei and Li, Chongxuan and Zhu, Jun},
  journal={Machine Intelligence Research},
  volume={22},
  number={4},
  pages={730--751},
  year={2025},
  publisher={Springer}
}

@article{wang2024one,
  title={One-step diffusion policy: Fast visuomotor policies via diffusion distillation},
  author={Wang, Zhendong and Li, Zhaoshuo and Mandlekar, Ajay and Xu, Zhenjia and Fan, Jiaojiao and Narang, Yashraj and Fan, Linxi and Zhu, Yuke and Balaji, Yogesh and Zhou, Mingyuan and others},
  journal={arXiv preprint arXiv:2410.21257},
  year={2024}
}

@inproceedings{liu2025reusing,
  title={From reusing to forecasting: Accelerating diffusion models with taylorseers},
  author={Liu, Jiacheng and Zou, Chang and Lyu, Yuanhuiyi and Chen, Junjie and Zhang, Linfeng},
  booktitle={2025 IEEE/CVF International Conference on Computer Vision (ICCV)},
  pages={15853--15863},
  year={2025},
  organization={IEEE}
}

@inproceedings{lyu2025fastercache,
  title={Fastercache: Training-free video diffusion model acceleration with high quality},
  author={Lyu, Zhengyao and Si, Chenyang and Song, Junhao and Yang, Zhenyu and Qiao, Yu and Liu, Ziwei and Wong, Kwan-Yee K},
  booktitle={International Conference on Learning Representations},
  volume={2025},
  pages={33132--33156},
  year={2025}
}

@inproceedings{lu2025parasolver,
  title={Parasolver: A hierarchical parallel integral solver for diffusion models},
  author={Lu, Jianrong and Zhu, Zhiyu and Hou, Junhui},
  booktitle={International Conference on Learning Representations},
  volume={2025},
  pages={41678--41704},
  year={2025}
}

@article{liu2026palm,
  title={Palm: Progress-aware policy learning via affordance reasoning for long-horizon robotic manipulation},
  author={Liu, Yuanzhe and Zhu, Jingyuan and Mo, Yuchen and Li, Gen and Cao, Xu and Jin, Jin and Shen, Yifan and Li, Zhengyuan and Yu, Tianjiao and Yuan, Wenzhen and others},
  journal={arXiv preprint arXiv:2601.07060},
  year={2026}
}

@article{yu2026coda,
  title={CoDA: Co-evolution of data engines and action policies},
  author={Yu, Tianjiao and Ou, Zhilin and Shen, Yifan and Li, Xinzhuo and Liu, Yuanzhe and Susladkar, Onkar Kishor and Wang, Fan and Lourentzou, Ismini},
  journal={arXiv preprint arXiv:2610.22362},
  year={2026}
}

@article{li2026robotic,
  title={Robotic Spatiotemporal Editing: A Unified Interface for Controllable Action Generation via Masked Action Reconstruction},
  author={Li, Yanbang and He, Bu and Tian, Yi and Huang, Yu-Chiao and Zhang, Chenyu and Chen, Ruoqu and Liu, Yuanzhe and Gao, Yuxiang and Xu, Mengdi},
  journal={arXiv preprint arXiv:2610.23002},
  year={2026}
}

@article{prasad2024consistency,
  title={Consistency policy: Accelerated visuomotor policies via consistency distillation},
  author={Prasad, Aaditya and Lin, Kevin and Wu, Jimmy and Zhou, Linqi and Bohg, Jeannette},
  journal={arXiv preprint arXiv:2405.07503},
  year={2024}
}

@article{lyu2026dido,
  title={DIDO: Distilling Interaction-Centric Dynamics into One-Step Denoising for World Action Models},
  author={Lyu, Jing and Bai, Shuanghao and Xiao, Runze and Liao, Zhenyu and Tan, Wenxing and Tang, Zihan and Shi, Ruochuan and Peng, Cheng and Ji, Yuheng and Wang, Yihao and others},
  journal={arXiv preprint arXiv:2609.15570},
  year={2026}
}

@article{ye2026gigaworld,
  title={GigaWorld-Policy: An Efficient Action-Centered World--Action Model},
  author={Ye, Angen and Wang, Boyuan and Ni, Chaojun and Huang, Guan and Zhao, Guosheng and Li, Hao and Li, Hengtao and Li, Jie and Lv, Jindi and Liu, Jingyu and others},
  journal={arXiv preprint arXiv:2603.17240},
  year={2026}
}

@article{team2026motubrain,
  title={Motubrain: An advanced world action model for robot control},
  author={Team, MotuBrain and Xiang, Chendong and Bao, Fan and Liu, Haitian and Tan, Hengkai and Bi, Hongzhe and Li, James and Liu, Jiabao and Pang, Jingrui and Jing, Kiro and others},
  journal={arXiv preprint arXiv:2604.27792},
  year={2026}
}

@article{chen2026abot,
  title={Abot-m0. 5: Unified mobility-and-manipulation world action model},
  author={Chen, Ronghan and Yang, Yandan and Tang, Zuojin and Huo, Dongjie and Lin, Tong and Wu, Haoning and Liu, Haoyun and Chen, Yuzhi and Zheng, Lulu and Yuan, Botai and others},
  journal={arXiv preprint arXiv:2607.00678},
  year={2026}
}

@article{team2026gigaworld,
  title={GigaWorld-Policy-0.5: A Faster and Stronger WAM Empowered by AutoResearch},
  author={Team, GigaWorld and Ye, Angen and Ma, Angyuan and Wang, Boyuan and Ni, Chaojun and Ye, Fangzheng and Huang, Guan and Li, Guo and Zhao, Guosheng and Yan, Haodong and others},
  journal={arXiv preprint arXiv:2607.13960},
  year={2026}
}

@article{intelligence2604pi0,
  title={{$\pi_{0.7}$}: a Steerable Generalist Robotic Foundation Model with Emergent Capabilities},
  author={Intelligence, Physical and Ai, Bo and Amin, Ali and Aniceto, R and Balakrishna, A and Balke, G and Black, K and Bokinsky, G and Cao, S and Charbonnier, T and others},
  journal={arXiv preprint arXiv:2604.15483},
  year={2026}
}

@article{xin2026prismwam,
  title={PrismWAM: Decoupling State Representations in World Action Models},
  author={Xin, Tianyu and Zhong, Wanqi and Hu, Bowen and Guo, Zhangchi and Wang, Lijie and Wang, Yiming and Liao, Haoran and Yu, Heyang and Tian, Xiaoyu and Yu, Zhiding and others},
  journal={arXiv preprint arXiv:2610.26564},
  year={2026}
}

@article{fei2025libero,
  title={Libero-plus: In-depth robustness analysis of vision-language-action models},
  author={Fei, Senyu and Wang, Siyin and Shi, Junhao and Dai, Zihao and Cai, Jikun and Qian, Pengfang and Ji, Li and He, Xinzhe and Zhang, Shiduo and Fei, Zhaoye and others},
  journal={arXiv preprint arXiv:2510.13626},
  year={2025}
}

@article{cen2025worldvla,
  title={Worldvla: Towards autoregressive action world model},
  author={Cen, Jun and Yu, Chaohui and Yuan, Hangjie and Jiang, Yuming and Huang, Siteng and Guo, Jiayan and Li, Xin and Song, Yibing and Luo, Hao and Wang, Fan and others},
  journal={arXiv preprint arXiv:2506.21539},
  year={2025}
}

@article{guo2024prediction,
  title={Prediction with action: Visual policy learning via joint denoising process},
  author={Guo, Yanjiang and Hu, Yucheng and Zhang, Jianke and Wang, Yen-Jen and Chen, Xiaoyu and Lu, Chaochao and Chen, Jianyu},
  journal={Advances in Neural Information Processing Systems},
  volume={37},
  pages={112386--112410},
  year={2024}
}

@article{sun2026himem,
  title={HiMem-WAM: Hierarchical Memory-Gated World Action Models for Robotic Manipulation},
  author={Sun, Xiaoquan and Zhang, Ruijian and Cao, Chen and Sun, Yihan and Chen, Jiahui and Xu, Zetian and Chen, Bo and Chen, Haijier and Yang, Zhen and Zhu, Jiarun and others},
  journal={arXiv preprint arXiv:2606.10363},
  year={2026}
}

@article{zhao2026frappe,
  title={Frappe: Infusing world modeling into generalist policies via multiple future representation alignment},
  author={Zhao, Han and Wang, Jingbo and Song, Wenxuan and Chen, Shuai and Liu, Yang and Wang, Yan and Li, Haoang and Wang, Donglin},
  journal={arXiv preprint arXiv:2602.17259},
  year={2026}
}

@article{yuan2026adaworldpolicy,
  title={AdaWorldPolicy: World-Model-Driven Diffusion Policy with Online Adaptive Learning for Robotic Manipulation},
  author={Yuan, Ge and Qiao, Qiyuan and Zhang, Jing and Xu, Dong},
  journal={arXiv preprint arXiv:2602.20057},
  year={2026}
}

@article{deng2026dexworldmodel,
  title={DexWorldModel: Causal Latent World Modeling towards Automated Learning of Embodied Tasks},
  author={Deng, Yueci and Liu, Guiliang and Jia, Kui},
  journal={arXiv preprint arXiv:2604.16484},
  year={2026}
}

@article{ma2026dit4dit,
  title={Dit4dit: Jointly modeling video dynamics and actions for generalizable robot control},
  author={Ma, Teli and Zheng, Jia and Wang, Zifan and Jiang, Chunli and Cui, Andy and Liang, Junwei and Yang, Shuo},
  journal={arXiv preprint arXiv:2603.10448},
  year={2026}
}

@article{yang2026memorywam,
  title={Memorywam: Efficient world action modeling with persistent memory},
  author={Yang, Sizhe and Mu, Juncheng and Wei, Tianming and Lu, Chenhao and Li, Xiaofan and Xu, Linning and Xue, Zhengrong and Yuan, Zhecheng and Lin, Dahua and Pang, Jiangmiao and others},
  journal={arXiv preprint arXiv:2606.20562},
  year={2026}
}

@inproceedings{du2024video,
  title={Video language planning},
  author={Du, Yilun and Yang, Sherry and Florence, Pete and Xia, Fei and Wahid, Ayzaan and Sermanet, Pierre and Yu, Tianhe and Abbeel, Pieter and Tenenbaum, Joshua B and Kaelbling, Leslie and others},
  booktitle={International Conference on Learning Representations},
  volume={2024},
  pages={31138--31155},
  year={2024}
}

@article{guo2026video,
  title={Video prediction policy 2: Predict better, act better},
  author={Guo, Yanjiang and Yan, Haodong and Zhong, Zhide and Zhang, Zhongru and Yang, Qingyuan and Lu, Qingzhou and Chen, Xiaoyu and Wang, Yen-Jen and Deng, Shuying and Yang, Chenghan and others},
  journal={arXiv preprint arXiv:2610.10270},
  year={2026}
}

@inproceedings{so2025pcm,
  title={PCM: Picard consistency model for fast parallel sampling of diffusion models},
  author={So, Junhyuk and Shin, Jiwoong and Jang, Chaeyeon and Park, Eunhyeok},
  booktitle={2025 IEEE/CVF Conference on Computer Vision and Pattern Recognition (CVPR)},
  pages={23313--23322},
  year={2025},
  organization={IEEE}
}

@article{liu2026efficient,
  title={Efficient World Action Model Inference with Adaptive Intermediate States},
  author={Liu, Zhinnan and Han, Haozhi and Zhang, Ruge and Ma, Teng and Ma, Tao and Liu, Zheng and Chen, Yifeng and Zhang, Yunquan and Cao, Ting and Liu, Yunxin and others},
  journal={arXiv preprint arXiv:2609.34608},
  year={2026}
}

@article{zuo2026mars,
  title={MARS: Systematic Multi-Level Acceleration for World Action Models},
  author={Zuo, Zengyuan and Zhang, Yongchang and Zhao, Guangyu and Zhang, Tianze and Wu, Biao and Fang, Meng and Zhong, Yiwu},
  journal={arXiv preprint arXiv:2610.17141},
  year={2026}
}

@article{zhang2026world,
  title={World Action Modeling with Progressive Visual Planning},
  author={Zhang, Fei and An, Zhaochong and Frost, Duncan and Wang, Yikai and Liu, Pengfei and Zhang, Ya and Drozdzal, Michal and Bar, Amir},
  journal={arXiv preprint arXiv:2610.02508},
  year={2026}
}

@article{yang2026realtime,
  title={Realtime-vla v2: Learning to run vlas fast, smooth, and accurate},
  author={Yang, Chen and Hu, Yucheng and Ma, Yunchao and Yang, Yunhuan and Tan, Jing and Fan, Haoqiang},
  journal={arXiv preprint arXiv:2603.26360},
  year={2026}
}

@article{niu2026realtime,
  title={Realtime-VLA FLASH: Speculative Inference Framework for Diffusion-based VLAs},
  author={Niu, Jiahui and Gu, Kefan and Zhao, Yucheng and Liang, Shengwen and Wang, Tiancai and Hu, Xing and Wang, Ying and Li, Huawei},
  journal={arXiv preprint arXiv:2605.13778},
  year={2026}
}
